\documentclass[11pt,a4paper]{article}

\PassOptionsToPackage{shortlabels,inline}{enumitem}
\usepackage[classic]{polyu-vclab}
\usepackage{mathtools}
\usepackage{multirow}
\usepackage{makecell}
\usepackage{tabularx}
\usepackage{xspace}
\usepackage{pifont}
\usepackage{multicol}
\usepackage{wrapfig}
\usepackage[numbers,sort&compress]{natbib}
\usepackage[capitalize]{cleveref}
\crefname{section}{Sec.}{Secs.}
\Crefname{section}{Section}{Sections}
\crefname{table}{Tab.}{Tabs.}
\Crefname{table}{Table}{Tables}

\newcommand{\model}{WorldGround3D\xspace}
\newcommand{\trainset}{WorldGround3D-1M\xspace}
\newcommand{\engine}{WorldGround3D-Engine\xspace}
\newcommand{\bench}{WorldGround3D-Bench\xspace}

\makeatletter
\DeclareRobustCommand\onedot{\futurelet\@let@token\@onedot}
\def\@onedot{\ifx\@let@token.\else.\null\fi\xspace}
\def\eg{\emph{e.g}\onedot} 
\def\ie{\emph{i.e}\onedot} 
 
 \def\vs{\emph{vs}\onedot}

\makeatother

\definecolor{okgreen}{HTML}{2E8B57}
\definecolor{partorange}{HTML}{D98A1E}
\definecolor{oursbg}{HTML}{FBE9EC}
\definecolor{oursred}{HTML}{F9E5E2}
\definecolor{groupbg}{HTML}{F3F4F6}
\definecolor{grouptext}{gray}{0.4}

\DeclareRobustCommand{\cmark}{\textcolor{okgreen}{\ding{51}}}
\DeclareRobustCommand{\xmark}{\textcolor{gray!60}{--}}
\DeclareRobustCommand{\pmark}{\tikz[baseline=-0.6ex]{%
  \draw[partorange,line width=0.5pt] (0,0) circle (0.7ex);
  \fill[partorange] (0,0) -- (90:0.7ex) arc (90:270:0.7ex) -- cycle;}}

\newcolumntype{Y}{>{\centering\arraybackslash}X}

\setlist[itemize]{leftmargin=*,topsep=2pt,itemsep=1pt,parsep=0pt}

\newtcolorbox{promptboxinner}[2][]{
    enhanced,
    colback=white,
    colframe=polyured,
    colbacktitle=polyured,
    coltitle=white,
    fonttitle=\sffamily\bfseries\footnotesize,
    fontupper=\sffamily\scriptsize\linespread{1.12}\selectfont\color{black!88},
    title={#2},
    boxrule=0.75pt,
    arc=3pt,
    outer arc=3pt,
    left=6pt,
    right=6pt,
    top=4.5pt,
    bottom=4.5pt,
    toptitle=3pt,
    bottomtitle=3pt,
    before skip=5pt,
    after skip=5pt,
    #1
}
\newenvironment{promptbox}[2][]{%
    \begin{promptboxinner}[#1]{#2}%
    \setlength{\columnsep}{14pt}\setlength{\multicolsep}{0pt}%
    \begin{multicols}{2}%
}{%
    \end{multicols}%
    \end{promptboxinner}%
}
\newcommand{\promptsec}[1]{\noindent\textcolor{polyured}{\textbf{#1}}}
\newcommand{\promptvar}[1]{\textcolor{polyured}{\texttt{#1}}}
\newcommand{\promptsep}{\par\vspace{2.5pt}\noindent\textcolor{polyured!25}{\rule{\linewidth}{0.5pt}}\par\vspace{2.5pt}}
\newenvironment{promptfloat}[1][!t]{%
    \begin{figure*}[#1]\vspace{-1mm}%
}{%
    \vspace{-2mm}\end{figure*}%
}
\newenvironment{promptlist}{%
    \begin{itemize}[leftmargin=1.1em, topsep=1.5pt, itemsep=1pt, parsep=0pt, label=\textcolor{polyured}{\tiny$\bullet$}]%
}{%
    \end{itemize}%
}

\setEyebrow{Preprint}
\DeclareRobustCommand{\PaperMonthYear}{%
  \ifcase\month
  \or January\or February\or March\or April\or May\or June
  \or July\or August\or September\or October\or November\or December
  \fi
  \space\number\year
}

\setPaperDate{\PaperMonthYear}

\shorttitle{WorldGround3D: Any-Prompt Monocular 3D Grounding in the Wild}

\setReportTag{Visual Computing Lab\,\textperiodcentered\,The Hong Kong Polytechnic University}

\papertitle{WorldGround3D: Any-Prompt Monocular\\
3D Grounding in the Wild}

\definecolor{nvgreen}{HTML}{76B900}
\newcommand{\atPolyU}{\textsuperscript{\textcolor{polyured}{\scalebox{1.25}{$\bullet$}}}}
\newcommand{\atNV}{\textsuperscript{\textcolor{nvgreen}{\scalebox{1.25}{$\bullet$}}}}

\setPartnerLogo[0.60cm]{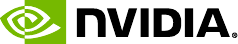}

\paperauthors{%
  \begin{tcolorbox}[enhanced, width=\linewidth, colback=white, colframe=white,
    boxrule=0pt, left=0pt, right=0pt, top=3pt, bottom=0pt, coltext=vclabink,
    before skip=-2.5pt, after skip=-1.7pt]
    {\fontsize{12pt}{16pt}\selectfont
     \begin{tabular*}{\linewidth}{@{}l@{\extracolsep{\fill}}lll@{}}
      Shihao~Wang\equalmark\atPolyU & Zhiyuan~Qi\equalmark\atPolyU & Xinyu~Wei\atPolyU & Yanjun~Guo\atPolyU \\
      Pengfei~Wang\atPolyU & Xuyang~Liu\atPolyU & Zhiding~Yu\atNV & Lei~Zhang\correspondmark\atPolyU
     \end{tabular*}\par}
    \vspace{3pt}
    {\color{polyured!25}\rule{\linewidth}{0.4pt}}\par
    \vspace{2pt}
    {\small\sffamily\color{vclabinksoft}%
     \textcolor{polyured}{$\bullet$}\,The Hong Kong Polytechnic University\hspace{1.6em}%
     \textcolor{nvgreen}{$\bullet$}\,NVIDIA\par
     \vspace{0.5pt}
     {\footnotesize\color{vclabmuted}$\dagger$\,Equal contribution\hspace{1.6em}%
      $\star$\,Corresponding author:\
      \href{mailto:cslzhang@comp.polyu.edu.hk}{\color{vclabinksoft}cslzhang@comp.polyu.edu.hk}}\par}
  \end{tcolorbox}%
}

\newcommand{\urlWebpage}{https://polyu-vclab.github.io/WorldGround3D-page/}
\newcommand{\urlDemo}{https://huggingface.co/spaces/VCLab-PolyU/WorldGround3D}
\newcommand{\urlGitHub}{https://github.com/PolyU-VCLab/WorldGround3D}
\newcommand{\urlDataset}{https://huggingface.co/datasets/VCLab-PolyU/WorldGround3D-Data}
\newcommand{\urlBenchmark}{https://huggingface.co/datasets/VCLab-PolyU/WorldGround3D-Bench}
\newcommand{\urlCheckpoint}{https://huggingface.co/VCLab-PolyU/WorldGround3D-2B}
\paperbadges{%
  \vclabproject[Webpage]{\urlWebpage}\;%
  \vclabdemo{\urlDemo}\;%
  \vclabcode[GitHub]{\urlGitHub}\;%
  \vclabdataset{\urlDataset}\;%
  \vclabiconbadge[vclabslate]{\faChartBar}{Benchmark}{\urlBenchmark}\;%
  \vclabmodel[Checkpoint]{\urlCheckpoint}%
}

\paperteaser{%
  \captionsetup{hypcap=false}%
  \includegraphics[width=\linewidth]{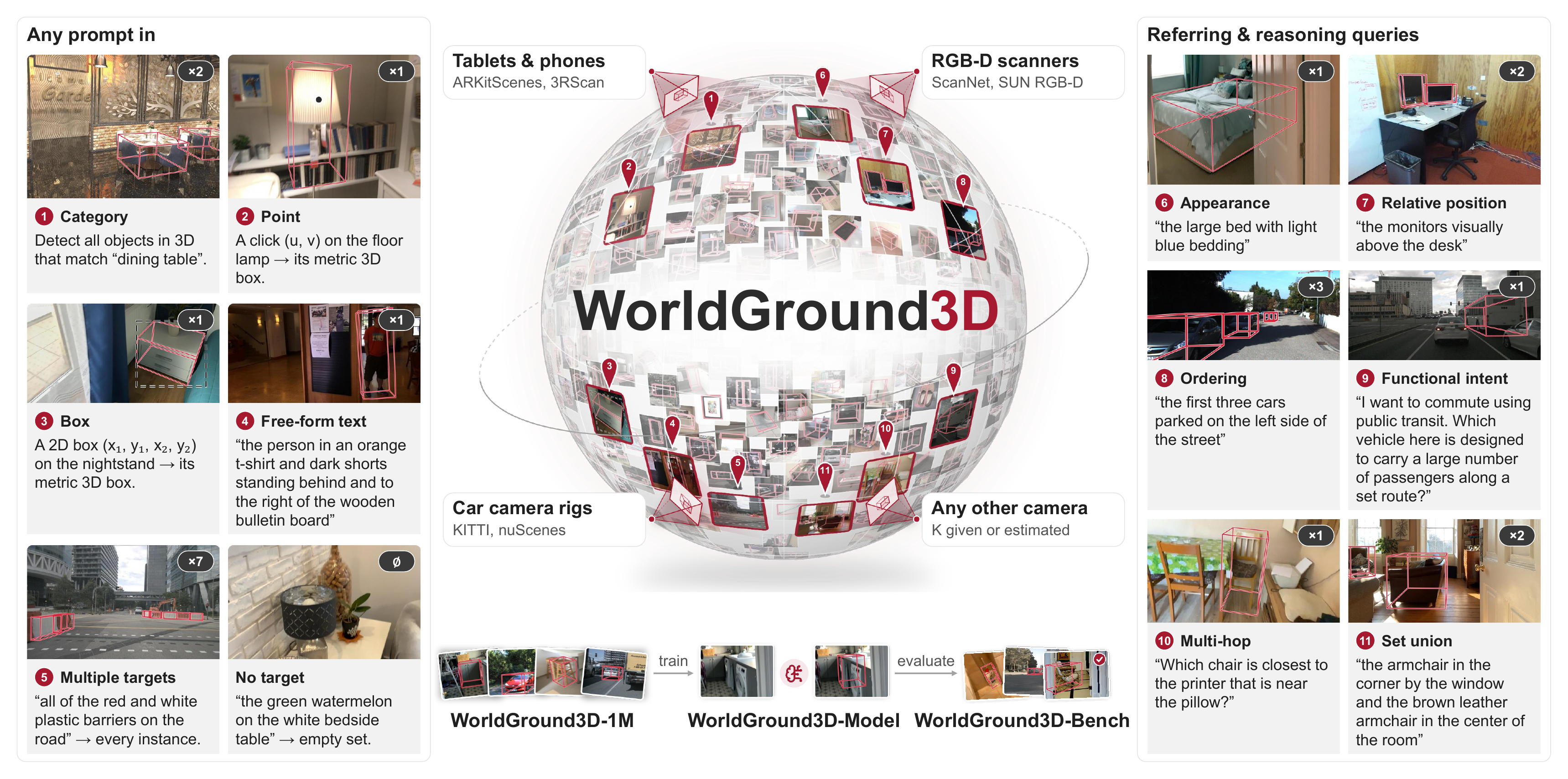}\\[-1pt]
  \captionof{figure}{%
    \textbf{\model predicts 3D bounding boxes for all matching targets from a single RGB image.}
    It supports diverse prompts---categories, visual prompts, and complex text queries involving appearance, spatial relations, human intent, and multi-condition composition. We further curate \textbf{\trainset} and \textbf{\bench} for large-scale training and evaluation.}%
  \label{fig:teaser}%
}

\begin{document}

\maketitleVCLab

\begin{vclabAbstract}
Driven by large-scale, multi-domain 3D data, recent monocular 3D detectors generalize across novel categories, scenes, and cameras.
However, most only support simple, direct prompts (e.g., category names, points, boxes) to identify targets. Natural requests, by contrast, often specify targets implicitly: they describe objects by appearance and spatial relations, indicate them through intent, or compose multiple constraints that current detectors struggle to handle.
To fill this gap, we present \textbf{WorldGround3D}, an any-prompt monocular 3D grounding system in-the-wild: given an image and a free-form language query, we identify all intended objects and predict their metric 3D boxes.
To this end, we develop \textbf{\engine} to convert 3D detection annotations into referring and reasoning queries with verified target sets, constructing \textbf{\trainset} (over 1M training queries) and \textbf{\bench}, a 17K-query human-reviewed benchmark spanning appearance, spatial referring, intent, and compositional reasoning.
Finally, we train \textbf{\model}, a VLM-based model that interprets visual and language prompts and decodes the complete target set in parallel.
\model achieves leading results on \bench, outperforming the strongest baseline by 14.3 ODS. Notably, it also generalizes to conventional 3D detection: WorldGround3D surpasses the state-of-the-art WildDet3D on Omni3D and WildDet3D-Bench, as well as in zero-shot transfer to unseen Argoverse 2 and ScanNet.
\end{vclabAbstract}

\section{Introduction}
\label{sec:intro}
Understanding the 3D geometry of objects is essential for agentic systems to interact with the physical world and act on user requests~\cite{huang2023visual, huang2023voxposer, rashid2023language}. Monocular 3D detection~\cite{mousavian20173d, brazil2023omni3d, zhang2023monodetr} estimates the locations, dimensions, and orientations of objects from a single RGB image. Recent 3D detectors have moved beyond closed-set detection~\cite{brazil2023omni3d,li2024unimode} toward in-the-wild perception, generalizing across categories, scenes, and cameras, and accepting category names, points, or boxes as prompts~\cite{huang2024training,yang20253d,zhang2025detect,yao2026open,huang2026wilddet3d}. However, real-world requests are rarely simple category names: objects may be referred to by appearance or spatial relations, implied through intent, or identified through compositional reasoning. For example, ``find something I can sit on while working at the desk'' requires both functional and spatial reasoning, and may refer to one, several, or no objects in the scene.

\begin{table*}[t]
\centering
\caption{\textbf{Comparison of 3D grounding settings.}
\model is the only framework that simultaneously supports in-the-wild monocular RGB input, direct prompts, referring and reasoning queries, and end-to-end metric 3D box prediction.
In the table, `\cmark' means supported, `\pmark'  means partially supported, and `\xmark' means not supported.}
\label{tab:setting_comparison}
\vspace{-0.5mm}
\footnotesize
\setlength{\tabcolsep}{5.5pt}
\renewcommand{\arraystretch}{0.96}
\resizebox{\textwidth}{!}{%
\begin{tabular}{ll l l c cc cc c c}
\toprule
\multirow{2}{*}{Paradigm} & \multirow{2}{*}{Method} & \multirow{2}{*}{Venue} & \multirow{2}{*}{Input} &
\multirow{2}{*}{In-wild} &
\multicolumn{2}{c}{Direct prompt} &
\multicolumn{2}{c}{Language query} &
\multirow{2}{*}{Metric 3D} &
\multirow{2}{*}{E2E} \\
\cmidrule(lr){6-7} \cmidrule(lr){8-9}
& & & & & Category & Point / box & Refer & Reason / intent & & \\
\midrule
\multirow{3}{*}{\textcolor{polyured}{\textit{Mono.\ 3D Det.}}}
& Cube R-CNN / Omni3D~\cite{brazil2023omni3d} & CVPR'23  & mono RGB      & \pmark & \cmark & \xmark & \xmark & \xmark & \cmark & \cmark \\
& DetAny3D~\cite{zhang2025detect}             & ICCV'25  & mono RGB      & \cmark & \pmark & \cmark & \xmark & \xmark & \cmark & \cmark \\
& WildDet3D~\cite{huang2026wilddet3d}         & arXiv'26 & mono RGB (+D) & \cmark & \cmark & \cmark & \xmark & \xmark & \cmark & \cmark \\
\cmidrule(lr){1-11}
\multirow{5}{*}{\textcolor{polyured}{\textit{3D Grounding / VLM}}}
& ScanRefer~\cite{chen2020scanrefer} / Multi3DRefer~\cite{zhang2023multi3drefer} & ECCV'20 / ICCV'23 & 3D scan & \xmark & \xmark & \xmark & \cmark & \xmark & \cmark & \cmark \\
& ScanReason~\cite{zhu2024scanreason}         & ECCV'24  & 3D scan       & \xmark & \xmark & \xmark & \cmark & \cmark & \cmark & \cmark \\
& Mono3DVG~\cite{zhan2024mono3dvg}            & AAAI'24  & mono (KITTI)  & \xmark & \xmark & \xmark & \cmark & \xmark & \cmark & \cmark \\
& Cube-LLM~\cite{cho2025language}             & ICLR'25  & mono RGB      & \pmark & \cmark & \cmark & \cmark & \pmark & \cmark & \cmark \\
\cmidrule(lr){1-11}
\textcolor{polyured}{\textit{2D VLM $\rightarrow$ 3D}}
& WildDet3D-Agent~\cite{huang2026wilddet3d}   & arXiv'26 & mono RGB      & \cmark & \xmark & \xmark & \cmark & \cmark & \cmark & \xmark \\
\midrule
\rowcolor{oursbg}
\textbf{Unified (ours)} & \textbf{WorldGround3D} & -- & mono RGB & \cmark & \cmark & \cmark & \cmark & \cmark & \cmark & \cmark \\
\bottomrule
\end{tabular}}
\vspace{-4.5mm}
\end{table*}

We therefore study \emph{any-prompt monocular 3D grounding in the wild}: predicting metric 3D boxes for all intended objects from a single RGB image and a free-form query. This couples language-based target resolution with monocular metric 3D estimation, whereas prior work addresses only one side. 3D grounding methods~\cite{chen2020scanrefer,achlioptas2020referit3d,zhang2023multi3drefer,zhu2024scanreason,lyu2024mmscan} support rich language but require indoor point clouds or posed RGB-D scans, and existing monocular grounding methods~\cite{guo2026u2enet,qu2026monovlm,li2026mono3dvg,lei2025bootstrapping,li2025dual} are limited to driving scenes or explicit descriptions,  while in-the-wild monocular 3D detectors~\cite{brazil2023omni3d,li2024unimode,zhang2025detect} accept only categories or 2D visual prompts. Cascading a 2D VLM with a promptable 3D detector is a natural alternative, but has clear limitations: imperfect 2D VLM boxes corrupt downstream ray back-projection, while the 3D detection stage blindly commits to the 2D proposals and cannot resolve spatial or occlusion ambiguities using 3D geometry. As shown in \cref{tab:setting_comparison}, to our knowledge, no prior framework unifies in-the-wild monocular input, free-form queries, and end-to-end metric 3D prediction.

End-to-end training for this task requires diverse language supervision on in-the-wild images, yet existing 3D grounding datasets are domain-specific and 3D detection datasets lack free-form queries. We thus build \engine to convert indoor and outdoor 3D detection annotations into referring and reasoning queries with verified sets of zero, one and multiple targets, constructing \trainset (over 1M queries) and \bench spanning appearance, spatial, intent, and compositional queries.

Our model, namely \model, follows one principle: \emph{reasoning in language space, lifting in geometry space}. A pretrained VLM interprets categories, visual prompts, and free-form queries to drive a parallel 3D decoder. \emph{2D-prior anchoring} grounds each query to an image-plane anchor, reducing 3D lifting to estimating depth, size, and orientation along the camera ray. Rather than supervising depth only at the box center or predicting dense pixel depth, \emph{geometry-consistent lifting} directly supervises each query with visible surface points during training, enriching geometric cues without overloading VLM features.

\model outperforms the strongest detector pipeline and VLM by +14.3 and +25.6 ODS, respectively on \bench. It surpasses WildDet3D~\cite{huang2026wilddet3d} on Omni3D~\cite{brazil2023omni3d} and WildDet3D-Bench~\cite{huang2026wilddet3d}, and in zero-shot transfer to Argoverse~2~\cite{wilson2023argoverse} (+6.2 ODS) and ScanNet~\cite{dai2017scannet} (+6.3 ODS). Our contributions are:
\begin{itemize}
    \item We unify direct, referring, and reasoning prompts under in-the-wild monocular 3D grounding to localize complete target sets in metric 3D.
    \item We build \engine to synthesize verified queries from existing 3D detection datasets, creating \trainset and \bench.
    \item We propose \model, a simple yet strong baseline that couples multi-prompt VLM reasoning with metric 3D lifting via 2D-prior anchoring and a train-only, geometry-consistent surface objective that adds no inference cost.
\end{itemize}

\begin{figure*}[t]
  \centering
  \includegraphics[width=1.0\linewidth]{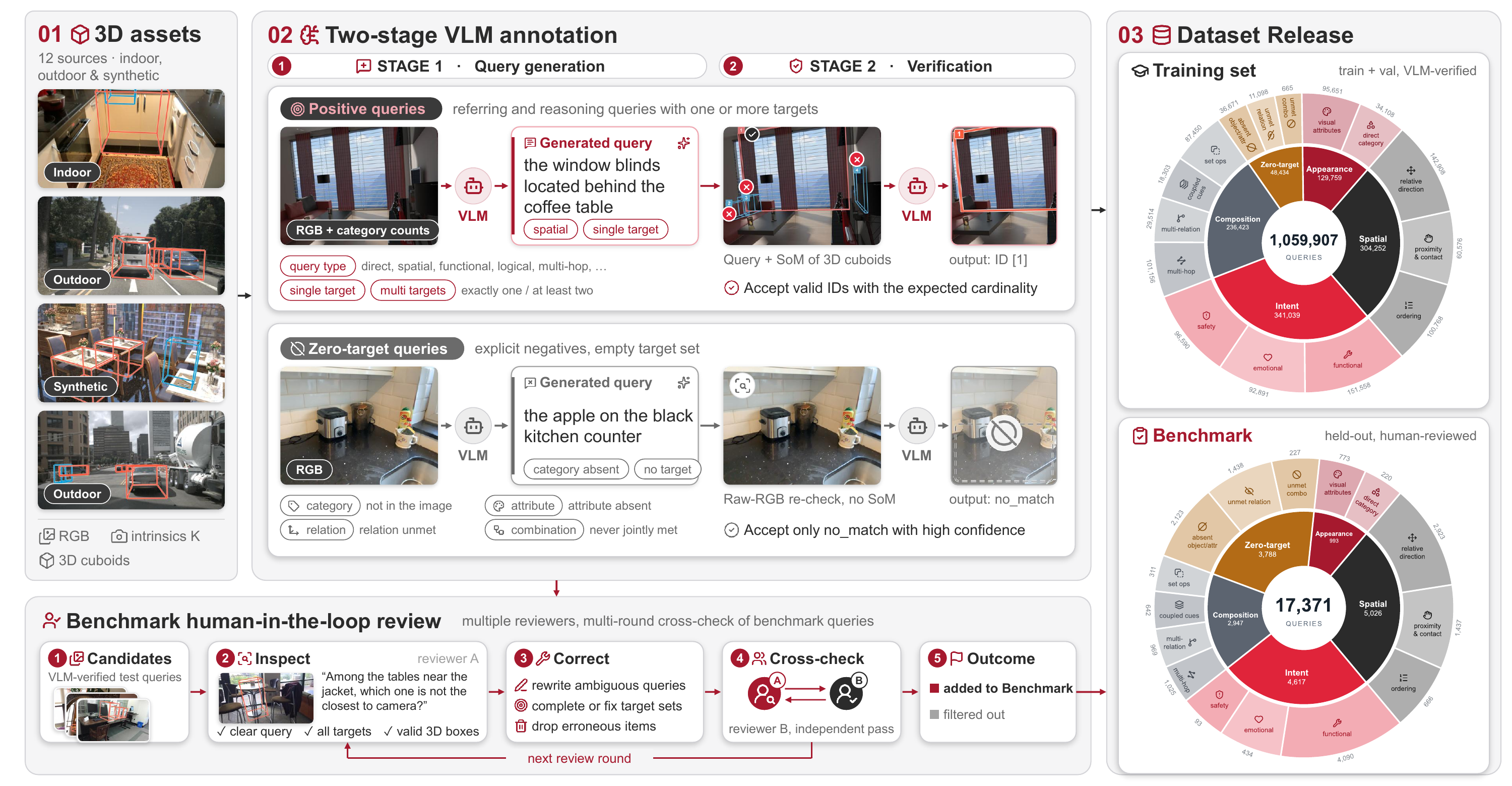}
  \vspace{-7mm}
  \caption{\textbf{Data construction pipeline of WorldGround3D.}
    A two-stage VLM engine generates free-form language queries over existing
    3D annotations and independently verifies their targets, producing
    positive and zero-target queries at scale; benchmark queries are
    further refined by multi-round human cross-checking to ensure target correctness.}
  \label{fig:pipeline}
  \vspace{-3mm}
\end{figure*}

\section{Related Work}

\noindent\textbf{Monocular 3D Detection and Grounding}.
Closed-set monocular 3D detectors like Cube R-CNN~\cite{brazil2023omni3d} and UniMODE~\cite{li2024unimode} train jointly across domains to bridge indoor--outdoor geometric discrepancies.
Open-vocabulary detectors relax class constraints via image-derived pseudo-3D labels~\cite{huang2024training}, decoupled class-agnostic lifting~\cite{yao2026open}, or end-to-end lifting from open-set 2D detectors~\cite{yang20253d}.
Promptable detectors such as DetAny3D~\cite{zhang2025detect} and WildDet3D~\cite{huang2026wilddet3d} further predict metric cuboids from text, point, or box prompts across diverse cameras, but target direct prompts and struggle with free-form contextual or implicit reasoning.
Conversely, 3D grounding benchmarks cover single-/multi-target referring~\cite{chen2020scanrefer,achlioptas2020referit3d,zhang2023multi3drefer,wang2024embodiedscan,lyu2024mmscan,arnaud2025locate} and implicit reasoning~\cite{zhu2024scanreason}, yet assume reconstructed 3D scans or posed RGB-D inputs, while monocular counterparts~\cite{zhan2024mono3dvg,guo2026u2enet,lei2025bootstrapping,li2025dual} focus on explicit traffic descriptions.
\bench complements both lines by benchmarking in-the-wild monocular 3D detection under referring and reasoning queries.

\noindent\textbf{Open-Vocabulary and Promptable Perception}.
Modern 2D localization builds on vision--language pretraining~\cite{radford2021learning} to align regions with categories or phrases~\cite{li2022grounded,liu2024grounding,liu2026omnicompass}, scaling through self-training~\cite{minderer2023scaling} or LLM supervision~\cite{fu2025llmdet}, while OWL-ViT~\cite{minderer2022simple} and T-Rex2~\cite{jiang2403t} accept both text and visual exemplars.
For implicit user intent, LISA~\cite{lai2024lisa} outputs 2D masks and RoboPoint~\cite{yuan2024robopoint} predicts affordance points.
Bringing such flexible prompting to monocular 3D is constrained by scarce free-form language in 3D detection datasets and limited domain diversity in 3D grounding datasets.
\engine bridges this gap by converting multi-domain 3D annotations into verified referring and reasoning target sets (\trainset).

\noindent\textbf{VLM-Based Perception}.
Following Pix2Seq~\cite{chen2021pix2seq}, VLMs typically generate box coordinates autoregressively~\cite{peng2023kosmos,chen2023shikra,you2024ferret}, refined via reinforcement learning~\cite{jiang2026detect} or parallel decoding~\cite{wang2026locateanything}.
In 3D, some VLMs consume 3D scene representations~\cite{hong20233d,huang2023embodied}, while others learn image-based spatial reasoning from unified 2D--3D supervision~\cite{chen2024spatialvlm,cho2025language}.
Recent VLM-based monocular 3D methods adopt staged 2D-to-3D training (MonoVLM~\cite{qu2026monovlm}) or lift grounded 2D regions via region prompts (GR3D~\cite{cheng2026grounded}).
Our \model instead decodes target sets in parallel, handling zero, one, or many targets via \emph{2D-prior anchoring} and \emph{geometry-consistent lifting}.

\section{WorldGround3D: Data \& Benchmark}
\label{sec:dataset}
\begin{figure*}[t]
  \centering
  \includegraphics[width=1.00\linewidth]{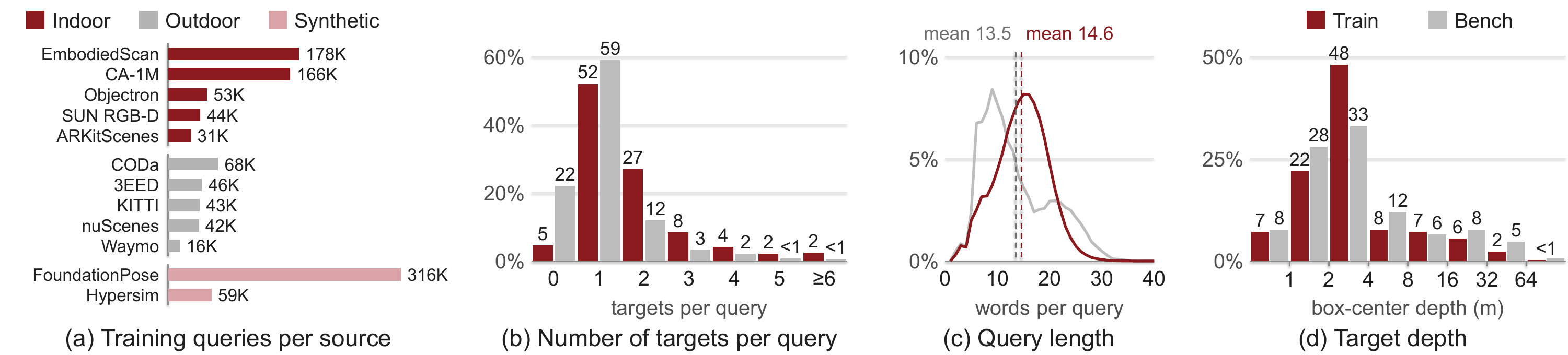}
  \vspace{-5mm}
  \caption{\textbf{Statistics of WorldGround3D.}
    (a) Training queries per source, grouped into real and synthetic sources.
    (b) Number of targets per query in the training set and the benchmark.
    (c) Distribution of query length in words.
    (d) Depth of target box centers in the camera frame,
    training set vs.\ benchmark.}
  \label{fig:stats}
  \vspace{-3mm}
\end{figure*}

Training in-the-wild 3D grounding models requires diverse imagery, metric 3D boxes, and rich language queries. To this end, we build \engine (\cref{fig:pipeline}) to turn 3D detection datasets into \trainset and human-verified \bench.

\subsection{\engine}
\label{sec:data_engine}

\noindent\textbf{Data Sources.}
We aggregate 12 public sources with 3D cuboid annotations, covering
both real and synthetic scenes
(\cref{fig:pipeline}, left).
The five indoor sources are EmbodiedScan~\cite{wang2024embodiedscan}, CA-1M~\cite{lazarow2025cubify}, Objectron~\cite{ahmadyan2021objectron}, SUN RGB-D~\cite{song2015sun}, and ARKitScenes~\cite{baruch2021arkitscenes}. The five outdoor sources are CODa~\cite{zhang2024toward}, 3EED~\cite{li20253eed}, KITTI~\cite{geiger2013vision}, nuScenes~\cite{caesar2020nuscenes}, and Waymo~\cite{sun2020scalability}, complemented by two synthetic sources from FoundationPose~\cite{wen2024foundationpose} and Hypersim~\cite{roberts2021hypersim}.
To prevent intra- and cross-source leakage (\eg, shared scans across EmbodiedScan, ARKitScenes, and Omni3D), we deduplicate strictly at the physical \emph{scene, room, and driving-sequence ID} level: all frames from any test scene of \bench or Omni3D are globally excluded across all training sources, while ScanNet~\cite{dai2017scannet} and Argoverse~2~\cite{wilson2023argoverse} are entirely held out as unseen OOD sets. As in Omni3D~\cite{brazil2023omni3d}, all sources are unified into RGB images, camera intrinsics, and category-labeled 3D cuboids.
The engine produces two kinds of queries: positive queries that refer to one or more annotated objects, and zero-target queries that match nothing in the image so that the model can learn to reject unmatched descriptions. Both types go through the same two-stage generate-then-verify process powered by Gemini~3.8 Flash~\cite{google2026gemini38flash}.

\noindent\textbf{\textit{Stage 1: query generation}}.
As shown in \cref{fig:pipeline}, we generate both positive
and zero-target queries (prompts are in \cref{sec:supp_engine_prompts}). For positive queries, the VLM sees the
image with annotated categories and instance counts. A scheduler
varies the query type and target cardinality for diversity.
For zero-target queries, the VLM sees only the raw image and
writes descriptions with no matching object, spanning category,
attribute, relation, and compositional negatives.

\noindent\textbf{\textit{Stage 2: verification}}.
For positive queries, we project the 3D cuboids of candidate instances
onto the image and draw them with instance IDs in the set-of-mark (SoM)
style~\cite{yang2023set}. The VLM sees the marked image, the query, and
the ID-to-category map, and selects the target IDs. A query is kept only if the selected IDs are valid and match the Stage-1 target cardinality, binding verified IDs directly to ground-truth 3D boxes.
For zero-target queries, the VLM judge re-checks each query on the raw image
without any marks, and only those verified to have no match are kept.

\subsection{\bench}
\label{sec:benchmark}

To evaluate free-form grounding without scene-memorization bias, \bench is built strictly on held-out physical scenes and driving sequences with zero scene- or sequence-level overlap with the training data. Alongside held-out in-domain (ID) test scenes, \bench includes two unseen out-of-domain (OOD) datasets: ScanNet~\cite{dai2017scannet} (indoor) and Argoverse~2~\cite{wilson2023argoverse} (outdoor). Candidate queries generated and verified by \engine (\cref{sec:data_engine}) undergo multi-round human cross-checking (\cref{fig:pipeline}, bottom). Five trained reviewers independently inspect each query against the image and projected 3D boxes to ensure unambiguous phrasing, complete target sets, and valid 3D boxes. Queries accepted by all five reviewers are kept; those rejected by at least four reviewers are dropped; the remaining repairable queries are corrected and re-enter the next round. Overall, 72\% of candidates were accepted directly, 19\% were rewritten, and 9\% were dropped. To mitigate phrasing bias from a single generator, we further perform linguistic augmentation using multiple distinct LLMs followed by human refinement to preserve naturalness and target fidelity across all queries.

\subsection{Dataset Statistics}
\label{sec:stats}

The training set contains more than 1M VLM-verified queries, and the benchmark contains 17,371 human-reviewed queries (\cref{fig:stats}).
The 12 training sources range from household interiors to urban streets (\cref{fig:stats}a).
Both the training set and the benchmark cover a full range of target counts, including zero, single and multiple-target queries (\cref{fig:stats}b).
In the training set, 27\% of queries have two targets and 4.6\% have none to provide box supervision. The benchmark elevates zero-target queries to 22\% to stress-test hallucination rejection. 
Queries have on average 14.6 words in training and 13.5 in the benchmark (\cref{fig:stats}c). 
They are further tagged with a taxonomy of five families (\emph{appearance}, \emph{spatial}, \emph{intent}, \emph{composition}, \emph{zero-target}) and 15 subcategories (\cref{fig:pipeline}, right).
Target depths range from below 1\,m to beyond 64\,m (\cref{fig:stats}d), covering both room-scale indoor scenes and large-scale outdoor scenes.

\begin{figure*}[t]
    \centering
    \includegraphics[width=1.0\textwidth]{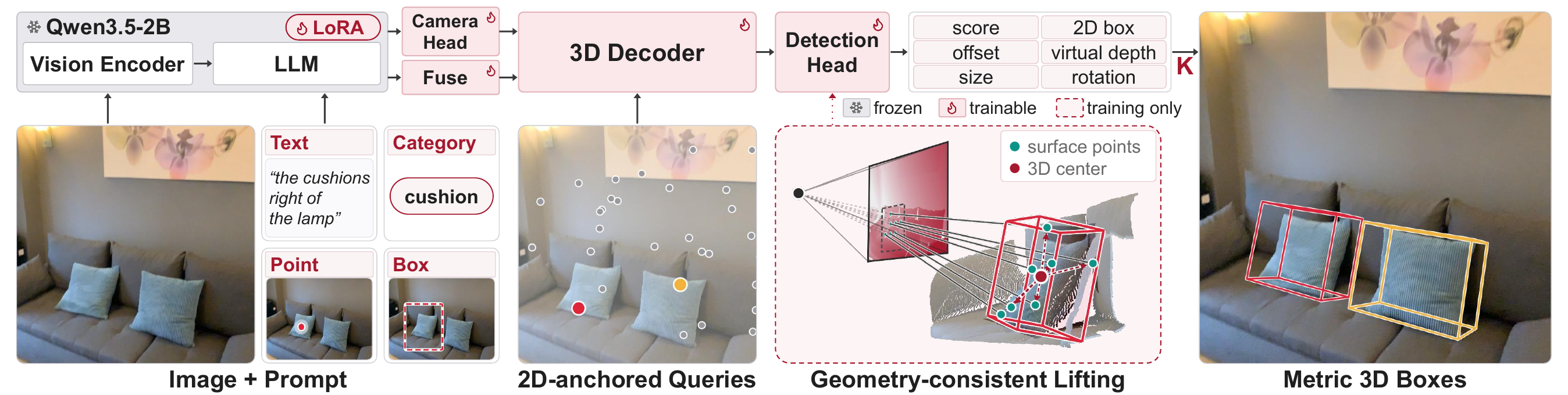}
    \vspace{-6mm}
    \caption{\textbf{Overview of \model.}
    A pretrained VLM interprets category, point, box, and free-form
    prompts. The Fuse module aggregates multi-layer VLM features,
    which, together with camera conditioning, drive 2D-anchored queries
    to decode the complete target set in parallel and lift it into
    metric 3D. Geometry-consistent surface supervision is used only
    during training.}
    \label{fig:method}
    \vspace{-5mm}
\end{figure*}

\section{\model: Model Training}
\label{sec:method}
As shown in \cref{fig:method}, \model interprets prompts in the VLM feature space~\cite{lin2025draw,lin2025perceive,wang2024mrmllm} and recovers metric 3D boxes via a specialized geometry decoder.
\subsection{Problem Formulation and Prompt Encoding}
\label{sec:method_overview}
Given an RGB image $I$, a prompt $P$, and optional camera intrinsics $K$, \model predicts $N$ candidate objects, each with a score, a 2D box, and a 3D box:
\begin{equation}
    \mathcal{Y}(I,P,K)
    =\{(s_i,b_i^{2D},B_i^{3D})\}_{i=1}^{N},
    \label{eq:task_formulation}
\end{equation}
where $s_i\in[0,1]$ is the prompt-conditioned targetness, $b_i^{2D}$ is a 2D box, and $B_i^{3D}=(\mathbf{c}_i,\mathbf{d}_i,\mathbf{R}_i)$ denotes the metric center, dimensions, and orientation. Retaining candidates with $s_i\ge0.35$ allows a prompt to select zero, one, or multiple targets.
Prompts are unified as text instructions to a LoRA-adapted VLM: category names fill a fixed template (\eg, ``Detect all objects in 3D that match this query: $c$.''), free-form expressions are passed verbatim, and visual prompts list $[0,1000]$-normalized point or box coordinates to predict one box per prompt in order. We use $N=600$ learned queries for language prompts, whereas for visual prompts $N$ matches the prompt count with one-to-one correspondence.

\subsection{2D-anchored 3D Set Decoding}
\label{sec:method_decoding}
\noindent\textbf{Multi-layer Fusion and Camera Head.}
We decode the complete target set in parallel from the VLM's hidden states. Motivated by the observations~\cite{meng2024deepstack, zhang2025cross} that shallow layers retain fine-grained spatial cues while deep layers encode resolved prompt semantics, we concatenate multi-layer hidden states and project them into a shared memory $\mathbf{M}$. To handle both calibrated and uncalibrated images, an auxiliary camera head predicts $\hat K$; metric decoding uses the given $K$ when available and $\hat K$ otherwise.

\noindent\textbf{2D-prior Anchoring and Canonical Lifting.}
Through \emph{2D-prior anchoring}, each query $\mathbf{q}_i$ is bound to a normalized image-plane anchor $\mathbf{a}_i$~\cite{liu2022dab} (learned for language prompts; initialized at the point or box center for visual prompts), unifying heterogeneous prompts into a shared 2D reference and constraining 3D localization along the camera ray through $\mathbf{a}_i$. Queries are refined by a DETR decoder~\cite{carion2020end,zhu2020deformable} over $\mathbf{M}$ with contrastive denoising queries~\cite{li2022dn,zhang2022dino} jittered inside or outside ground-truth 2D boxes to stabilize bipartite matching. From each query, the head regresses $b_i^{2D}$, the projected 3D center offset from $\mathbf{a}_i$, $\mathbf{d}_i$, and a 6D rotation for $\mathbf{R}_i$. To mitigate scale-depth ambiguity across heterogeneous cameras~\cite{brazil2023omni3d}, the head predicts virtual depth under a canonical focal length $f_{\mathrm{ref}}=900$, rescaled by $\sqrt{f_x f_y}/f_{\mathrm{ref}}$ and back-projected along the camera ray to recover $\hat{\mathbf{c}}_i$. During training, ground-truth $K$ is always used for virtual-depth encoding, matching, and metric decoding, so $\hat K$ receives only camera supervision without destabilizing 3D box gradients. At inference, metric geometry is recovered with the given $K$, or with the predicted $\hat K$ for uncalibrated images.

\begin{table*}[t]
\centering
\caption{\textbf{Main results on \bench.} We report ODS (\%) by query category, ID/OOD split, and overall AP (\%), ATE, ASE, AOE, ODS, and zero-target rejection (ZT, \%).}

\vspace{-0.5mm}
\label{tab:main_results}
\footnotesize
\setlength{\tabcolsep}{2.4pt}
\renewcommand{\arraystretch}{0.99}
\resizebox{\textwidth}{!}{%
\begin{tabular}{l*{12}{c}}
\toprule
& \multicolumn{4}{c}{\textbf{Query Category} ($\text{ODS}\uparrow$)} & \multicolumn{2}{c}{\textbf{Domain} ($\text{ODS}\uparrow$)} & \multicolumn{6}{c}{\textbf{Overall Leaderboard}} \\
\cmidrule(lr){2-5}\cmidrule(lr){6-7}\cmidrule(lr){8-13}
Method & Appear. & Spatial & Intent & Comp. & ID & OOD & \textbf{AP}$\uparrow$ & ATE$\downarrow$ & ASE$\downarrow$ & AOE$\downarrow$ & ZT$\uparrow$ & \textbf{ODS}$\uparrow$ \\
\midrule
\rowcolor{groupbg} \multicolumn{13}{l}{\emph{\textbf{Proprietary Commercial VLMs}}} \\
GPT-6 Astra~\cite{openai2026gpt6astra} & 15.14 & 21.98 & 28.81 & 21.22 & 21.51 & 28.71 & 20.61 & 0.776 & 0.764 & 0.722 & 41.79 & 22.61 \\
Gemini 4 Argon~\cite{google2026gemini4argon} & 23.40 & 29.41 & 39.29 & 29.88 & 30.36 & 35.23 & 31.16 & 0.730 & 0.715 & 0.644 & 58.18 & 30.76 \\
\midrule
\rowcolor{groupbg} \multicolumn{13}{l}{\emph{\textbf{Open-Source Generalist \& Embodied VLMs}}} \\
MiMo-Embodied-7B~\cite{hao2025mimo} & 0.61 & 0.62 & 1.24 & 0.62 & 1.03 & 0.43 & 0.27 & 0.991 & 0.984 & 0.982 & 37.25 & 0.85 \\
HY-Embodied VLM 1.0~\cite{wang2026hy} & 0.67 & 1.23 & 1.46 & 1.15 & 1.10 & 1.52 & 0.44 & 0.986 & 0.985 & 0.974 & 29.38 & 1.14 \\
RynnBrain-1.1-9B~\cite{li2026rynnbrain} & 1.76 & 2.83 & 6.80 & 2.70 & 4.54 & 1.04 & 1.99 & 0.953 & 0.956 & 0.924 & 75.05 & 3.78 \\
Nemotron-3.5-VL-120B~\cite{jhunjhunwala2026nemotron} & 3.52 & 6.59 & 7.34 & 6.57 & 6.34 & 11.09 & 5.80 & 0.936 & 0.934 & 0.912 & \underline{78.41} & 6.53 \\
Cosmos3-Nano Reasoner~\cite{nvidia2026cosmos3} & 15.19 & 14.85 & 22.51 & 15.15 & 15.67 & 20.36 & 16.11 & 0.820 & 0.848 & 0.829 & 51.48 & 16.46 \\
Qwen3.5-9B~\cite{qwen3.5} & 29.88 & 23.23 & 34.43 & 24.35 & 26.57 & 16.94 & 20.81 & 0.745 & 0.727 & 0.660 & 0.61 & 24.88 \\
GLM-5.3~\cite{zeng2026glm} & 0.94 & 1.36 & 1.81 & 1.09 & 1.36 & 1.08 & 0.56 & 0.987 & 0.981 & 0.974 & 52.88 & 1.24 \\
Kimi K3~\cite{team2026kimi} & 10.53 & 14.77 & 17.10 & 14.23 & 13.99 & 18.36 & 14.03 & 0.859 & 0.847 & 0.839 & \textbf{81.89} & 14.60 \\
\midrule
\rowcolor{groupbg} \multicolumn{13}{l}{\emph{\textbf{Promptable 3D Detector Pipeline}}} \\
WildDet3D~\cite{huang2026wilddet3d} & \underline{48.99} & 39.20 & 37.76 & 37.41 & 37.55 & 35.00 & 29.53 & \underline{0.595} & \underline{0.647} & \underline{0.393} & 4.91 & 37.51 \\
WildDet3D-Agent~\cite{huang2026wilddet3d} & 46.28 & \underline{39.48} & \underline{47.22} & \underline{39.98} & \underline{42.40} & \underline{40.56} & \underline{47.91} & 0.644 & 0.712 & 0.558 & 12.67 & \underline{42.06} \\
\midrule
\rowcolor{oursred} \textbf{\model} & \textbf{57.81} & \textbf{53.39} & \textbf{60.98} & \textbf{53.59} & \textbf{56.89} & \textbf{52.45} & \textbf{59.15} & \textbf{0.528} & \textbf{0.504} & \textbf{0.363} & 77.98 & \textbf{56.31} \\
\bottomrule
\end{tabular}}
\vspace{-4mm}
\end{table*}

\subsection{Geometry-consistent Lifting}
\label{sec:method_lifting}
Box labels supervise depth only at the object center, which often lies in empty space, whereas visual evidence resides on visible surfaces. Rather than adding a dense pixel-depth head, we supervise each query with its visible surface geometry. During training, pixels $(u_{i,k}, v_{i,k})$ with valid depth $z_{i,k}$ (native or LDCM-completed~\cite{yu2026large}) inside the ground-truth 2D box of matched object $i$ are back-projected as
\begin{equation}
  \mathbf{p}^{\mathrm{surf}}_{i,k} = z_{i,k} K^{-1}[u_{i,k}, v_{i,k}, 1]^\top,
\end{equation}
and filtered to lie inside its ground-truth 3D box, largely discarding background, occluders, and boundary artifacts without instance masks. We sample up to $16$ points over a $4\times 4$ grid inside the 2D box. A lightweight train-only MLP head $g(\mathbf{q}_i, \tilde{\mathbf{u}}_{i,k})$ takes the object query $\mathbf{q}_i$ and normalized coordinates $\tilde{\mathbf{u}}_{i,k} = (u_{i,k}/W, v_{i,k}/H) \in [0, 1]^2$ (without $K$ or ray inputs). To stay consistent with the focal-normalized decoder, $g$ predicts surface offsets in virtual space relative to $(f_{\mathrm{ref}}/\sqrt{f_x f_y})\hat{\mathbf{c}}_i$, which are rescaled by ground-truth $K$ to metric $\hat{\mathbf{p}}^{\mathrm{surf}}_{i,k}$. We apply Smooth-$L_1$ loss in metric space over valid points $m_{i,k}\in\{0,1\}$ across matched objects $\mathcal{I}_{+}$:
\begin{equation}
    \mathcal{L}_{\mathrm{lift}}
    =\frac{1}{|\mathcal{I}_{+}|}
      \sum_{i\in\mathcal{I}_{+}}
      \frac{\sum_k m_{i,k}\,
      \ell_{\mathrm{S1}}(
      \hat{\mathbf{p}}^{\mathrm{surf}}_{i,k},
      \mathbf{p}^{\mathrm{surf}}_{i,k})}
      {\sum_k m_{i,k}} .
    \label{eq:loss_lift}
\end{equation}
Since predicted surface points are expressed relative to $\hat{\mathbf{c}}_i$, gradients of $\mathcal{L}_{\mathrm{lift}}$ flow into the predicted center and depth, supplementing center-only box supervision while keeping $g$ focal-invariant; $g$ is discarded at inference.

\subsection{Training Objective}
\label{sec:method_training}
Predictions are matched to ground truth via Hungarian assignment on targetness, 2D $L_1$/GIoU, and projected centers for language prompts, or by prompt order for visual prompts, producing $\mathcal{L}_{\mathrm{det}}$ and auxiliary/denoising loss $\mathcal{L}_{\mathrm{aux+dn}}$. The camera head is trained with log-focal and principal-point errors ($\mathcal{L}_{\mathrm{cam}}$). The total objective is
\begin{equation}
    \mathcal{L}
    =\mathcal{L}_{\mathrm{det}}
     +\mathcal{L}_{\mathrm{aux+dn}}
     +\lambda_{\mathrm{cam}}\mathcal{L}_{\mathrm{cam}}
     +\lambda_{\mathrm{lift}}\mathcal{L}_{\mathrm{lift}} ,
    \label{eq:loss_total}
\end{equation}
with $\lambda_{\mathrm{cam}}=1.0$ and $\lambda_{\mathrm{lift}}=0.2$.

\begin{table*}[t]
\centering
\caption{\textbf{Out-of-domain category-prompt transfer} on Argoverse~2 and ScanNet (RGB only). $^\S$Depth model trained on target datasets.}
\vspace{-0.5mm}
\label{tab:zeroshot}
\footnotesize
\setlength{\tabcolsep}{4.5pt}
\renewcommand{\arraystretch}{0.96}
\resizebox{\textwidth}{!}{%
\begin{tabular}{l*{10}{c}}
\toprule
& \multicolumn{5}{c}{\textbf{Argoverse~2} (Outdoor OOD)} & \multicolumn{5}{c}{\textbf{ScanNet} (Indoor OOD)} \\
\cmidrule(lr){2-6}\cmidrule(lr){7-11}
Method & AP$\uparrow$ & mATE$\downarrow$ & mASE$\downarrow$ & mAOE$\downarrow$ & \textbf{ODS}$\uparrow$ & AP$\uparrow$ & mATE$\downarrow$ & mASE$\downarrow$ & mAOE$\downarrow$ & \textbf{ODS}$\uparrow$ \\
\midrule
Cube R-CNN~\cite{brazil2023omni3d} & 8.6 & 0.903 & 0.867 & 0.953 & 8.9 & 20.0 & 0.733 & 0.774 & 0.921 & 19.5 \\
OVM3D-Det$^\S$~\cite{huang2024training} & 7.7 & 0.914 & 0.893 & 0.899 & 8.8 & 15.6 & 0.798 & 0.871 & 0.818 & 16.3 \\
3D-MOOD Swin-B~\cite{yang20253d} & 14.7 & 0.755 & 0.680 & 0.580 & 23.8 & 28.8 & 0.612 & \underline{0.706} & 0.655 & 31.5 \\
WildDet3D~\cite{huang2026wilddet3d} & \underline{43.4} & \underline{0.714} & \underline{0.645} & \underline{0.526} & \underline{40.3} & \underline{56.5} & \underline{0.601} & 0.720 & \underline{0.437} & \underline{48.9} \\
\rowcolor{oursred} \textbf{\model} & \textbf{52.7} & \textbf{0.662} & \textbf{0.608} & \textbf{0.520} & \textbf{46.5} & \textbf{63.8} & \textbf{0.572} & \textbf{0.669} & \textbf{0.359} & \textbf{55.2} \\
\bottomrule
\end{tabular}}
\vspace{-2mm}
\end{table*}

\begin{table*}[t]
\centering
\caption{\textbf{Omni3D test results}. $^\ddagger$2D boxes from Cube R-CNN detections. Best results are in \textbf{bold} and second-best are \underline{underlined}.}
\label{tab:omni3d}
\vspace{-0.5mm}
\footnotesize
\setlength{\tabcolsep}{2.8pt}
\renewcommand{\arraystretch}{0.96}
\resizebox{\textwidth}{!}{%
\begin{tabular}{l*{9}{c}}
\toprule
& \multicolumn{5}{c}{\textbf{Indoor}} & \multicolumn{3}{c}{\textbf{Outdoor}} & \textbf{Overall} \\
\cmidrule(lr){2-6}\cmidrule(lr){7-9}\cmidrule(lr){10-10}
Method & SUNRGBD & Hypersim & ARKit & Objectron & $\textbf{AP}_{3D}^{\text{in}}$$\uparrow$ & KITTI & nuScenes & $\textbf{AP}_{3D}^{\text{out}}$$\uparrow$ & $\textbf{AP}_{3D}$$\uparrow$ \\
\midrule
\rowcolor{groupbg} \multicolumn{10}{l}{\emph{\textbf{Category Prompt} (text category query)}} \\
Cube R-CNN~\cite{brazil2023omni3d} & 15.3 & 7.5 & 41.7 & 50.8 & 28.8 & 32.6 & 30.1 & 31.4 & 23.3 \\
Uni-MODE~\cite{li2024unimode} & 23.0 & 8.1 & 48.0 & 66.1 & 36.3 & 29.2 & \textbf{36.0} & 32.6 & 28.2 \\
OVMono3D$^\ddagger$~\cite{yao2026open} & 15.2 & 7.8 & 41.6 & 58.9 & 30.9 & 25.5 & 24.3 & 24.9 & 23.0 \\
DetAny3D$^\ddagger$~\cite{zhang2025detect} & 19.0 & 7.2 & 46.1 & 54.4 & 31.7 & 31.6 & 31.0 & 31.3 & 24.9 \\
3D-MOOD Swin-B~\cite{yang20253d} & 23.8 & 9.1 & 53.9 & \underline{67.9} & 38.7 & 31.4 & \underline{35.8} & 33.6 & 30.0 \\
WildDet3D~\cite{huang2026wilddet3d} & \underline{38.9} & \textbf{16.5} & \textbf{64.6} & 60.5 & \underline{45.1} & \underline{37.0} & 31.7 & \underline{34.4} & \underline{34.2} \\
\rowcolor{oursred} \textbf{\model} & \textbf{40.3} & \underline{12.0} & \underline{63.4} & \textbf{68.1} & \textbf{46.0} & \textbf{40.1} & 34.1 & \textbf{37.1} & \textbf{35.2} \\
\midrule
\rowcolor{groupbg} \multicolumn{10}{l}{\emph{\textbf{Visual Prompt} (ground-truth 2D box)}} \\
OVMono3D-LIFT~\cite{yao2026open} & 23.2 & 11.9 & 54.2 & \underline{63.5} & 38.2 & 31.4 & 32.5 & 32.0 & 29.6 \\
DetAny3D~\cite{zhang2025detect} & \textbf{46.1} & 16.0 & 50.6 & 56.8 & 42.4 & 38.7 & \textbf{37.6} & 38.2 & 34.4 \\
WildDet3D~\cite{huang2026wilddet3d} & 43.1 & \textbf{17.3} & \underline{66.6} & 60.8 & \underline{47.0} & \underline{44.3} & \underline{35.3} & \underline{39.8} & \underline{36.4} \\
\rowcolor{oursred} \textbf{\model} & \underline{44.0} & \underline{16.9} & \textbf{69.2} & \textbf{68.0} & \textbf{49.5} & \textbf{45.9} & 34.8 & \textbf{40.4} & \textbf{38.4} \\
\bottomrule
\end{tabular}}
\vspace{-3mm}
\end{table*}

\section{Experiments}
\label{sec:experiments}

We evaluate \model on free-form 3D grounding, zero-shot transfer, and standard/open-vocabulary 3D detection across category and box prompts.  On \bench, Argoverse~2~\cite{wilson2023argoverse}, ScanNet~\cite{dai2017scannet}, and WildDet3D-Bench~\cite{huang2026wilddet3d}, predictions are matched by 3D center distance $\text{AP}_{\text{cd}}$~\cite{caesar2020nuscenes,yang20253d,huang2026wilddet3d} and summarized into $\text{ODS}=\frac{1}{6}[3\,\text{AP}_{\text{cd}}+(1-\text{ATE})+(1-\text{ASE})+(1-\text{AOE})]$, with zero-target rejection accuracy (ZT) on \bench. On Omni3D~\cite{brazil2023omni3d}, we report $\text{AP}_{3D}$ over IoU $[0.05:0.05:0.50]$. Detailed VLM and baseline evaluation protocols are provided in \cref{sec:supp_eval_protocols}.

\begin{figure*}[t]
\centering
\includegraphics[width=\textwidth]{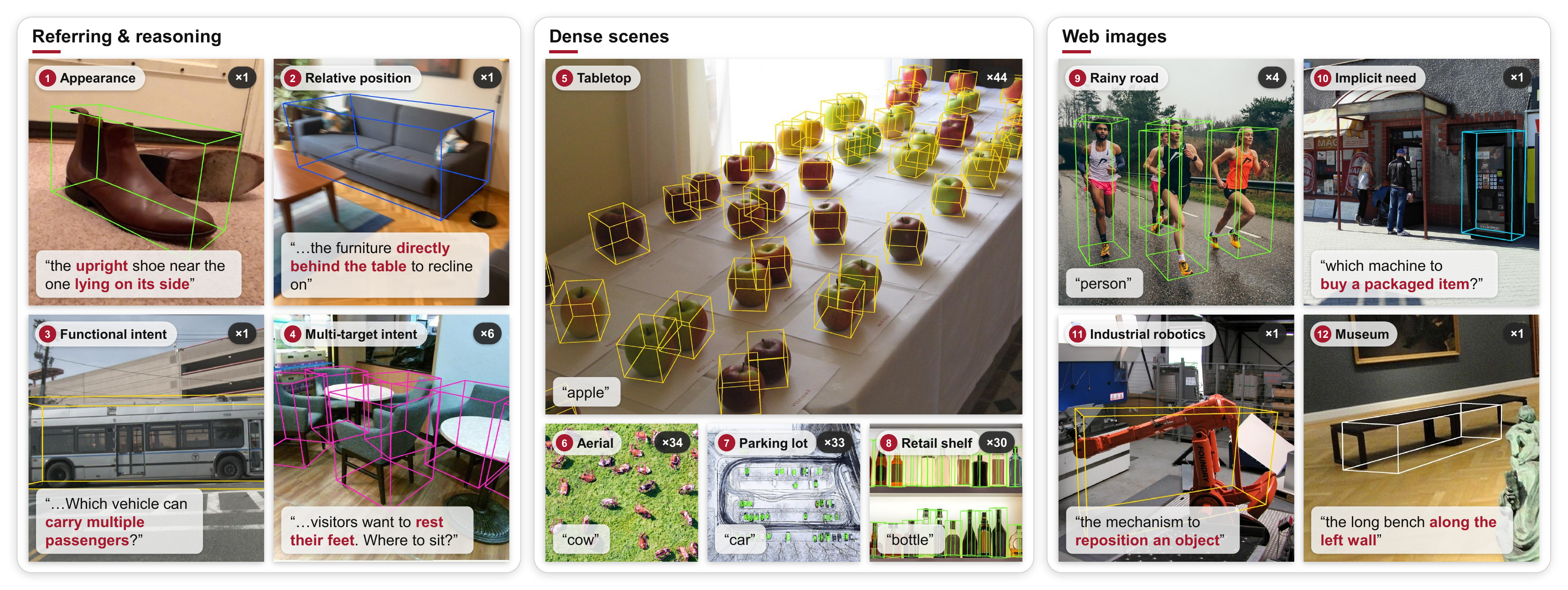}
\vspace{-7mm}
\caption{\textbf{Qualitative results of \model} from text queries only. Left: referring and reasoning; middle: dense scenes; right: web images with estimated intrinsics. $\times N$: number of predicted boxes.}
\label{fig:vis_main}
\vspace{-1mm}
\end{figure*}

\subsection{Main Results}

The main results are presented in \cref{tab:main_results} -- \cref{tab:wilddet3d_bench}, from which we have the following findings. 

\noindent\textbf{End-to-end 3D grounding bridges reasoning and geometry.} \cref{tab:main_results} compares against representative baselines (omitting~\cite{qu2026monovlm,cho2025language,cheng2026grounded,man2026locateanything3d} without public weights).
Previous paradigms show complementary limits: standalone VLMs address implicit intent yet lack metric geometry, whereas WildDet3D focuses only on direct appearance, degrading on relational, intent, and compositional queries while hallucinating on empty targets.
Cascading a 2D VLM (WildDet3D-Agent) recovers semantics, but noisy 2D boxes corrupt 3D lifting, hurting appearance accuracy and inflating geometric errors.
Lifting 2D-anchored queries end-to-end, \model breaks this trade-off: it reaches \textbf{56.31} ODS (\textbf{+14.3} over WildDet3D-Agent, \textbf{+25.6} over Gemini~4 Argon), leading every query category and both domain splits with the lowest ATE, ASE, and AOE, while rejecting 78.0\% of zero-target queries.

\noindent\textbf{Canonical virtual-depth lifting generalizes zero-shot to unseen domains.}
In \cref{tab:zeroshot}, \model transfers zero-shot to Argoverse~2 (\textbf{+6.2} ODS) and ScanNet (\textbf{+6.3} ODS) over WildDet3D without target-domain depth priors, and leads every metric on both datasets. Because depth is regressed as canonical virtual depth and rescaled by the true focal length, the same decoder serves the telephoto car cameras of Argoverse~2 and the handheld RGB-D scans of ScanNet without per-domain tuning.

\begin{wraptable}{r}{0.46\linewidth}
\vspace{-1.1em}
\centering
\caption{\textbf{WildDet3D-Bench results} under category and 2D-box prompts (input RGB only).}
\vspace{-0.5mm}
\label{tab:wilddet3d_bench}
\footnotesize
\setlength{\tabcolsep}{2.5pt}
\renewcommand{\arraystretch}{0.95}
\begin{tabularx}{\linewidth}{@{}l*{4}{Y}@{}}
\toprule
Method & $\text{AP}_r$$\uparrow$ & $\text{AP}_c$$\uparrow$ & $\text{AP}_f$$\uparrow$ & \textbf{AP$_{cd}$}$\uparrow$ \\
\midrule
\rowcolor{groupbg} \multicolumn{5}{l}{\emph{\textbf{Category Prompt}}} \\
3D-MOOD~\cite{yang20253d} & 2.4 & 2.1 & 2.6 & 2.3 \\
WildDet3D~\cite{huang2026wilddet3d} & \underline{28.3} & \underline{21.6} & \underline{18.7} & \underline{22.6} \\
\rowcolor{oursred} \textbf{\model} & \textbf{33.7} & \textbf{24.6} & \textbf{22.1} & \textbf{26.3} \\
\midrule
\rowcolor{groupbg} \multicolumn{5}{l}{\emph{\textbf{Visual Prompt} (ground-truth 2D box)}} \\
OVMono3D-LIFT~\cite{yao2026open} & 7.4 & 8.8 & 5.1 & 7.7 \\
DetAny3D~\cite{zhang2025detect} & 9.9 & 7.4 & 6.3 & 7.8 \\
WildDet3D~\cite{huang2026wilddet3d} & \underline{30.0} & \underline{24.2} & \underline{20.3} & \underline{24.8} \\
\rowcolor{oursred} \textbf{\model} & \textbf{36.6} & \textbf{29.6} & \textbf{27.8} & \textbf{31.0} \\
\bottomrule
\end{tabularx}
\vspace{-0.5em}
\end{wraptable}

\noindent\textbf{Free-form grounding preserves standard 3D detection.}
In \cref{tab:omni3d}, \model surpasses specialized detectors on Omni3D, reaching \textbf{35.2} $\text{AP}_{3D}$ under category prompts and \textbf{38.4} $\text{AP}_{3D}$ under 2D-box prompts (\textbf{+2.5} $\text{AP}_{3D}^{\text{in}}$ and \textbf{+0.6} $\text{AP}_{3D}^{\text{out}}$ over WildDet3D). The remaining gaps are on Hypersim and nuScenes, where distant and densely packed objects would benefit from high-resolution ROI cropping.

\noindent\textbf{2D-prior anchoring and language supervision strengthen multi-prompt perception.}
On WildDet3D-Bench (\cref{tab:wilddet3d_bench}), 2D-prior anchoring allows a single decoder to unify text and box prompts, while diverse referring/reasoning supervision enriches visual-semantic alignment across rare and common classes---outperforming WildDet3D under category (\textbf{+3.7} $\text{AP}_{\text{cd}}$; +5.4 $\text{AP}_r$, +3.0 $\text{AP}_c$) and 2D-box (\textbf{+6.2} $\text{AP}_{\text{cd}}$; +6.6 $\text{AP}_r$, +5.4 $\text{AP}_c$) prompts.

\noindent\textbf{Visualization}.
\cref{fig:vis_main} illustrates text-only predictions across three regimes.
On referring and reasoning queries (1--4), \model{} interprets attributes, spatial relations, and implicit functional intent, returning either a single disambiguated object or the complete multi-target set.
In dense scenes (5--8), parallel set decoding localizes 30--44 overlapping instances in one forward pass across wide depth and scale ranges, preserving coherent 3D orientations under heavy occlusion without the truncation issues of autoregressive VLMs.
On uncalibrated web images (9--12), predicted intrinsics $\hat{K}$ paired with canonical virtual depth enable zero-shot transfer across unseen domains and different viewpoints, recovering plausible metric cuboids without target-domain priors.
Side-by-side baseline comparisons and failure cases (\eg, severe truncation or ambiguous focal crops) are provided in \cref{sec:supp_qualitative}.

\subsection{Ablation Study}
\label{sec:ablation}

\begin{table*}[t]
\centering
\caption{\textbf{Ablation study of \model.} All design variants are trained on 10\% of the training data excluding the Full Data.}
\label{tab:ablation}
\vspace{-0.5mm}
\footnotesize
\setlength{\tabcolsep}{2.6pt}
\renewcommand{\arraystretch}{0.96}
\resizebox{\textwidth}{!}{%
\begin{tabular}{ll*{9}{c}}
\toprule
& & \multicolumn{5}{c}{\textbf{\bench}} & \multicolumn{2}{c}{\textbf{Omni3D} ($\text{AP}_{3D}$)} & \multicolumn{2}{c}{\textbf{OOD} (ODS)} \\
\cmidrule(lr){3-7}\cmidrule(lr){8-9}\cmidrule(lr){10-11}
Group & Variant & \textbf{AP}$\uparrow$ & ATE$\downarrow$ & ASE$\downarrow$ & AOE$\downarrow$ & \textbf{ODS}$\uparrow$ & Cat.$\uparrow$ & Box$\uparrow$ & AV2$\uparrow$ & ScanNet$\uparrow$ \\
\midrule
\rowcolor{oursred} \emph{Default (10\%)} & \textbf{Baseline} & \underline{52.34} & \underline{0.564} & \underline{0.512} & \underline{0.441} & \underline{50.87} & \underline{28.95} & \underline{28.93} & \underline{45.28} & 53.13 \\
\midrule
\multirow{2}{*}{\emph{VLM \& Decoding}}
 & w/o Multi-layer fuse & 49.27 & 0.603 & 0.543 & 0.452 & 48.00 & 26.93 & 27.32 & 40.27 & 50.27 \\
 & w/o Query denoising & 48.79 & 0.595 & 0.545 & 0.468 & 47.59 & 25.46 & 26.68 & 39.12 & 49.86 \\
\cmidrule(lr){1-11}
\emph{Camera \& Depth}
 & w/o Virtual depth & 49.13 & 0.597 & 0.535 & 0.457 & 48.08 & 28.24 & 28.57 & 25.70 & 52.11 \\
\cmidrule(lr){1-11}
\multirow{2}{*}{\emph{Surface Lifting}}
 & w/o Surface lifting & 50.72 & 0.583 & 0.530 & 0.446 & 49.38 & 27.27 & 27.45 & 40.14 & 51.01 \\
 & Pixel depth head & 47.13 & 0.607 & 0.541 & 0.498 & 46.13 & 26.72 & 26.94 & 32.14 & 47.94 \\
\midrule
\multirow{2}{*}{\emph{Data \& Scale}}
 & w/o WorldGround3D-1M & 38.07 & 0.612 & 0.584 & 0.489 & 40.95 & 27.61 & 28.00 & 41.13 & \underline{53.16} \\
 & Full Data & \textbf{59.15} & \textbf{0.528} & \textbf{0.504} & \textbf{0.363} & \textbf{56.31} & \textbf{35.16} & \textbf{38.35} & \textbf{46.50} & \textbf{55.23} \\
\bottomrule
\end{tabular}}
\vspace{-1mm}
\end{table*}

\cref{tab:ablation} ablates key components on 10\% training data.

\noindent\textbf{Multi-layer fusion and denoising stabilize parallel set decoding.}
Shallow VLM layers retain fine-grained spatial cues attenuated in deep layers; removing multi-layer fusion drops \bench ODS by 2.87 and Omni3D category $\text{AP}_{3D}$ by 2.02, while removing contrastive denoising drops \bench ODS by 3.28 and Argoverse~2 ODS by 6.16 due to destabilized bipartite label assignments.

\noindent\textbf{Virtual depth is critical for cross-camera generalization.}
Regressing raw metric depth without virtual depth causes a minor indoor drop (-1.02 on ScanNet) but a severe collapse on unseen outdoor cameras (-19.58 ODS on Argoverse~2), proving that focal normalization is essential for cross-camera generalization.

\noindent\textbf{Object-centric surface lifting beats dense pixel depth.}
Removing surface lifting degrades \bench (-1.49 ODS) and Omni3D (-1.68 $\text{AP}_{3D}$) as empty-space box centers under-constrain object extent, whereas a dense pixel-depth head hurts performance (-4.74 ODS) by forcing VLM features to model background depth.

\noindent\textbf{Language diversity drives reasoning.}
Excluding \trainset drops \bench by 9.92 ODS while leaving category-level ScanNet unchanged, isolating referring/reasoning supervision from raw 3D box scale; full-data training further lifts Omni3D by +6.21/+9.42 $\text{AP}_{3D}$ and \bench to \textbf{56.31} ODS.

\section{Conclusion}
We presented \model, an end-to-end framework for any-prompt monocular 3D grounding in the wild built on the principle of \emph{reasoning in language space, lifting in geometry space}. Through \emph{2D-prior anchoring}, \model unifies categories, points, boxes, and free-form queries onto image-plane anchors and camera rays, while \emph{geometry-consistent lifting} supervises full 3D cuboids with visible surface geometry during training without burdening VLM features with dense pixel depth. Trained on \trainset, \model largely narrows the gap between semantic reasoning and metric 3D localization, while remaining competitive with specialized detectors and generalizing better to long-tailed categories and to unseen domains.

\vspace{+1mm}
\noindent\textbf{Limitations}. Our current model relies on standard VLM downsampling without specialized long-range designs. Consequently, distant targets (\eg, far vehicles) retain coarse visual cues, slightly limiting 3D precision. Adaptive zoom-in is left for future work.

{
  \small
  \bibliography{main}
}

\clearpage
\appendix
\renewcommand{\thetable}{S\arabic{table}}
\renewcommand{\thefigure}{S\arabic{figure}}
\renewcommand{\theequation}{S\arabic{equation}}
\setcounter{table}{0}
\setcounter{figure}{0}
\setcounter{equation}{0}

\begin{center}
  {\Large\bfseries\color{vclabink} Appendix}
\end{center}

\noindent
This appendix provides qualitative/failure analyses, prompt templates, baseline protocols, and implementation details referenced in the main paper:
\begin{itemize}
    \item \textbf{\cref{sec:supp_qualitative} Qualitative Comparisons \& Failure Cases}: Comparisons against Gemini~4 Argon and WildDet3D on referring/reasoning queries, visual prompts, and dense scenes, together with representative failure cases.
    \item \textbf{\cref{sec:supp_data_engine} \engine{} \& Dataset Details}: Unified 3D geometry representation, the complete query-generation and verification prompts for positive and zero-target queries, and the taxonomy and source distribution of \bench{}.
    \item \textbf{\cref{sec:supp_eval_protocols} Baseline Protocols}: Inference and parsing for VLMs and WildDet3D-Agent.
    \item \textbf{\cref{sec:supp_model_exp} Implementation Details}: Architecture and training details of \model{}.
\end{itemize}

\section{Qualitative Comparisons \& Failure Cases}
\label{sec:supp_qualitative}

\begin{figure*}[!tp]
    \centering
    \includegraphics[width=\textwidth]{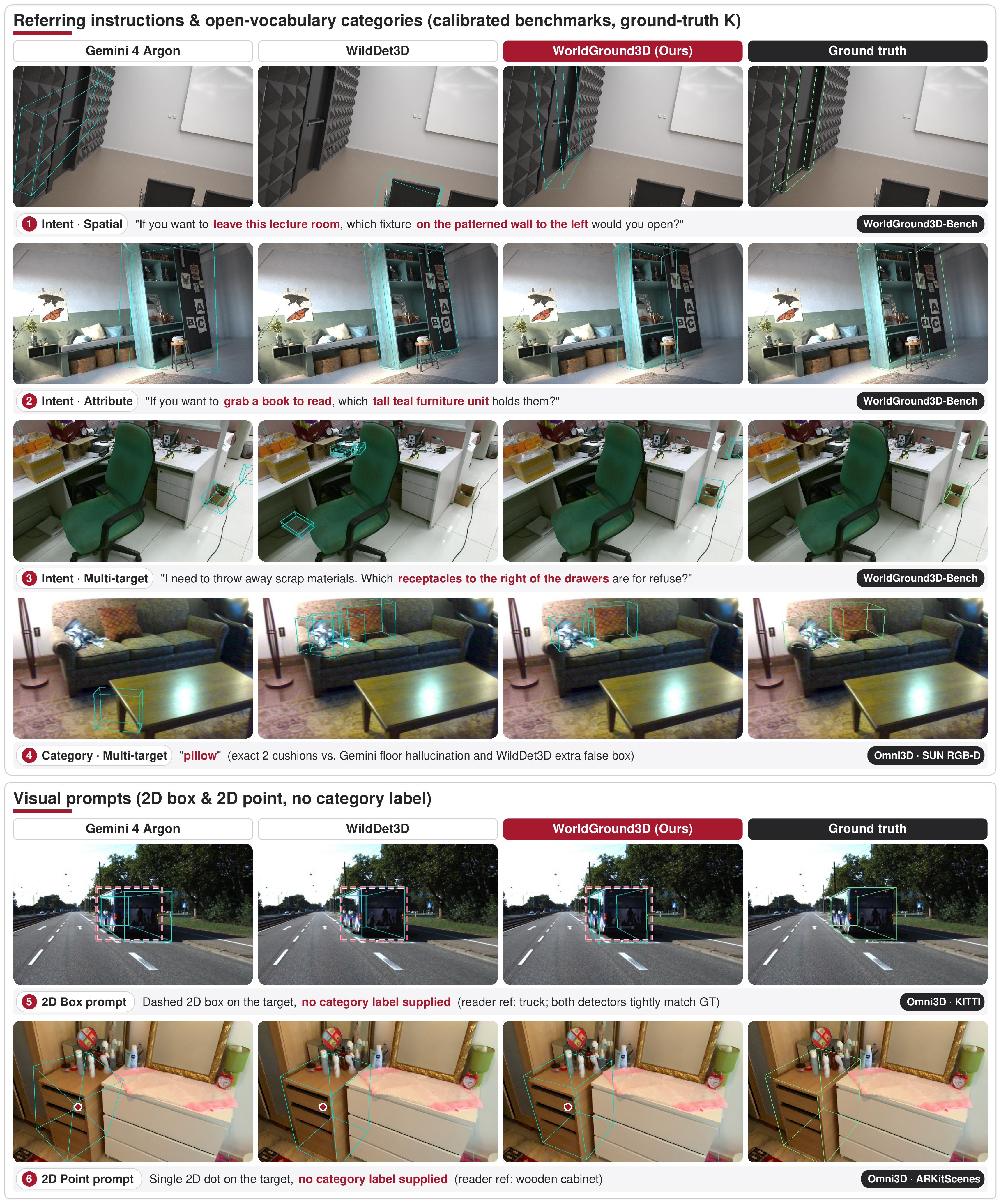}
    \vspace{-3mm}
    \caption{\textbf{Qualitative comparisons on calibrated benchmarks.}
    \textbf{Rows 1--4}: referring/reasoning instructions on \bench{} (rows~1--3) and open-vocabulary category grounding on Omni3D-SUN RGB-D~\cite{brazil2023omni3d,song2015sun} (row~4).
    \textbf{Rows 5--6}: category-free 2D-box and 2D-point visual prompts on Omni3D (KITTI~\cite{geiger2013vision} and ARKitScenes~\cite{baruch2021arkitscenes}). All models use identical RGB inputs and ground-truth intrinsics $K$.}
    \label{fig:supp_comp_main}
\end{figure*}

\begin{figure*}[!tp]
    \centering
    \includegraphics[width=\textwidth]{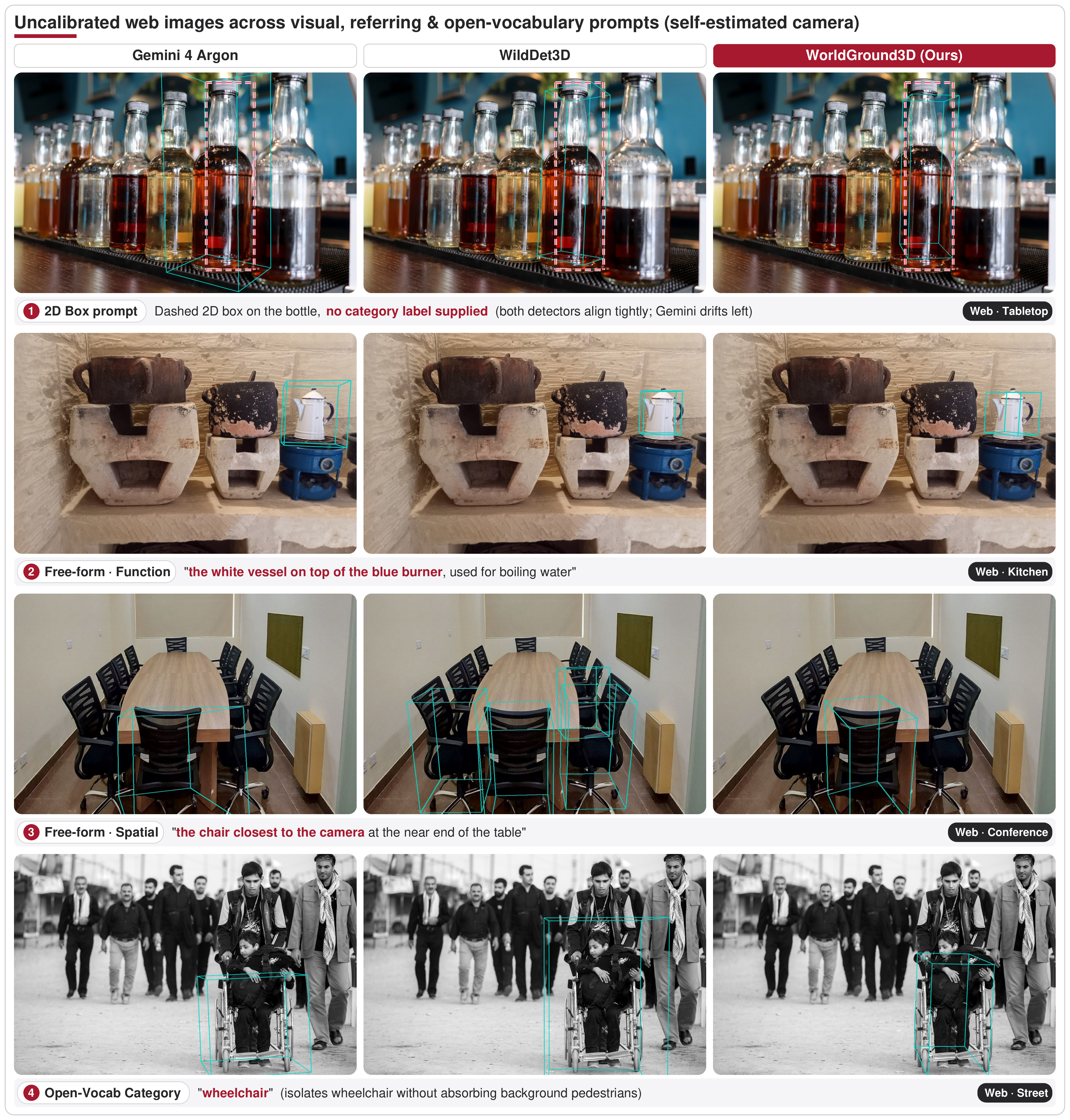}
    \vspace{-3mm}
    \caption{\textbf{Qualitative comparisons on uncalibrated web images.}
    Each model estimates its own camera intrinsics $\hat{K}$ from RGB alone across visual (row~1), referring/reasoning (rows~2--3), and open-vocabulary category (row~4) prompts.}
    \label{fig:supp_comp_web}
\end{figure*}

\begin{figure*}[!tp]
    \centering
    \includegraphics[width=\textwidth]{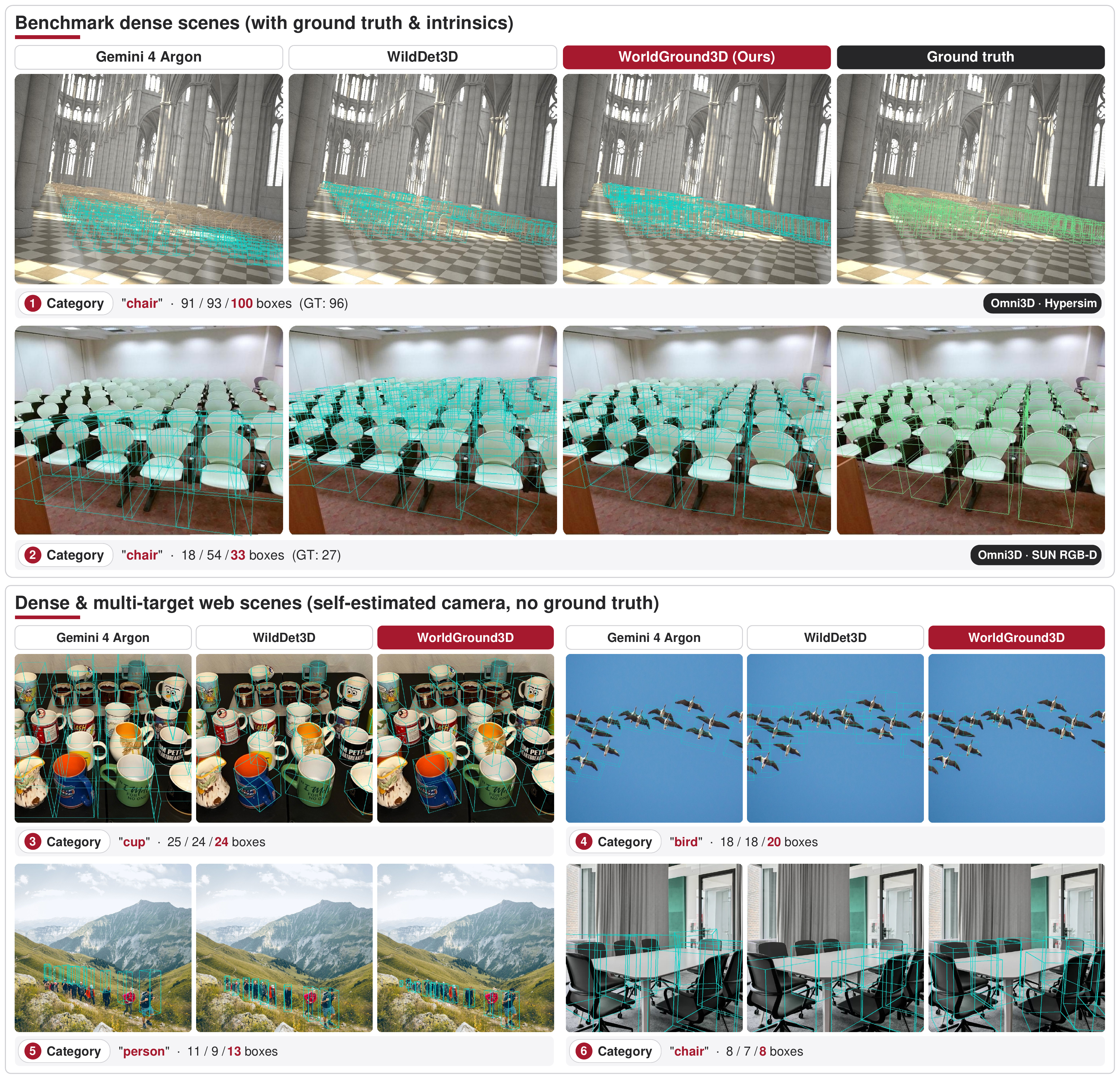}
    \vspace{-5mm}
    \caption{\textbf{Qualitative comparisons on dense and multi-target scenes.}
    Top: calibrated benchmark scenes with ground-truth $K$ (cases~1--2). Bottom: uncalibrated web scenes with self-estimated $\hat{K}$ spanning tabletop cups, flying birds, mountain hikers, and conference chairs (cases~3--6). Box counts are reported as Gemini~4 Argon / WildDet3D / \model{}.}
    \label{fig:supp_comp_dense}
\end{figure*}

\begin{figure*}[!t]
    \centering
    \includegraphics[width=\textwidth]{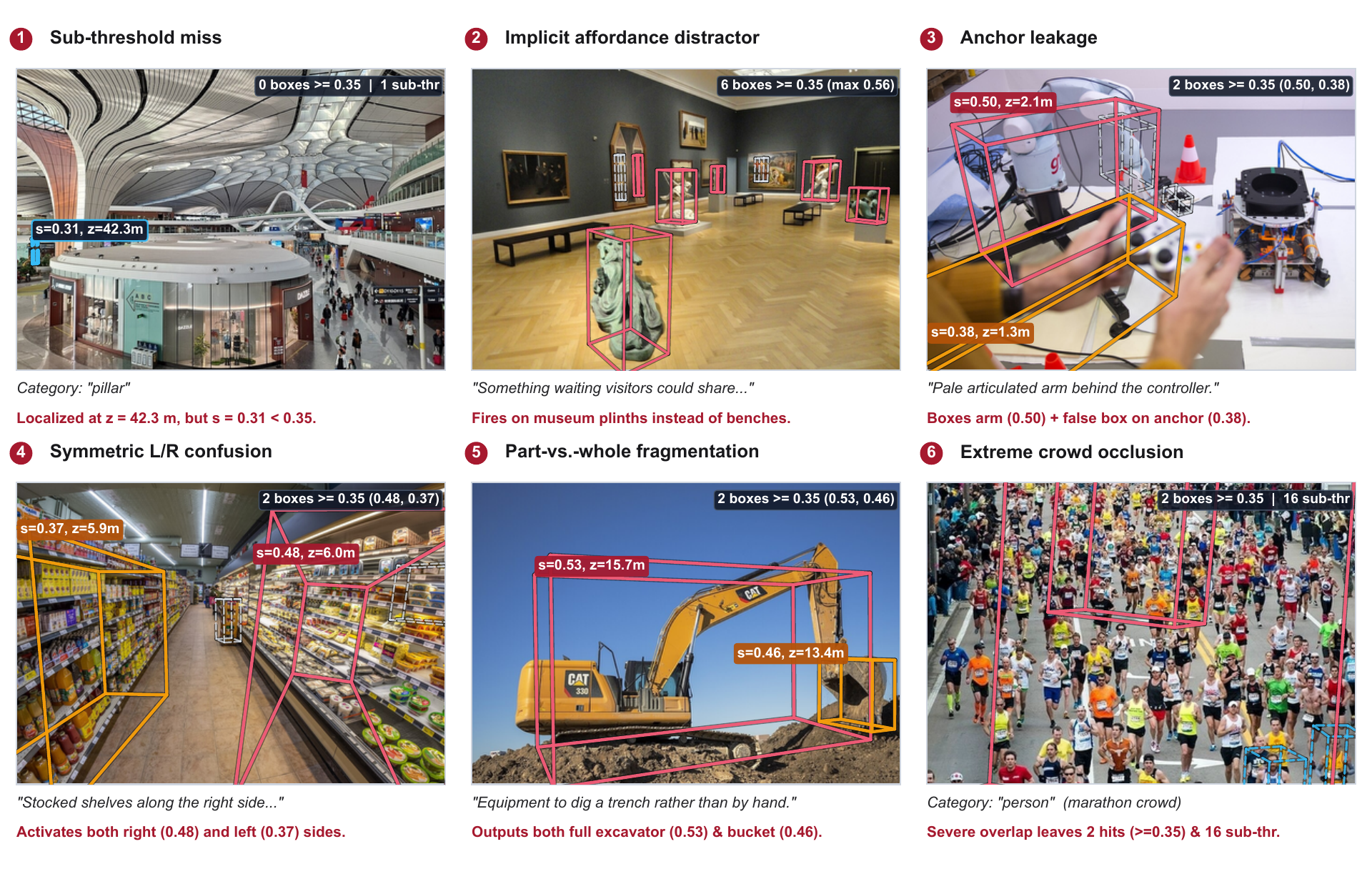}
    \vspace{-6mm}
    \caption{\textbf{Representative failure modes on web images.}
    Solid cuboids show \model{} predictions with $s_i \ge 0.35$ (amber marks secondary false positives), while dashed cuboids indicate sub-threshold candidates ($0.25 \le s_i < 0.35$).}
    \label{fig:supp_failure_cases}
    \vspace{-2mm}
\end{figure*}

\subsection{Baseline Comparisons}
\label{sec:supp_side_by_side}

\noindent\textbf{Visualization Setup.}
We compare \textbf{\model{}}, \textbf{WildDet3D}~\cite{huang2026wilddet3d}, and \textbf{Gemini~4 Argon}~\cite{google2026gemini4argon} on existing calibrated benchmarks and uncalibrated web images, covering category, 2D-box, 2D-point, referring, reasoning, and dense multi-target queries. On calibrated benchmarks, all models receive the RGB image and ground-truth intrinsics $K$; on uncalibrated web images, each model predicts its own intrinsics $\hat{K}$ to project 3D boxes. Detector outputs are shown at a confidence threshold of $s_i \ge 0.35$.

\vspace{+1mm}
\noindent\textbf{Main Observations.}
\cref{fig:supp_comp_main,fig:supp_comp_web,fig:supp_comp_dense} highlight three consistent strengths of \model{}:
\begin{itemize}
    \item \textbf{Picking the Right Objects}: As can be seen from rows~1--4 in \cref{fig:supp_comp_main} and rows~3--4 in \cref{fig:supp_comp_web}, on spatial, attribute, multi-target intent, and open-vocabulary queries, WildDet3D produces false positives and includes background region in its predictions, whereas \model{} accurately detects the intended single- or multi-target set.
    \item \textbf{Accurate Metric 3D Geometry}: On category-free visual prompts and explicit functional instructions (rows~5--6 in \cref{fig:supp_comp_main}; rows~1--2 in \cref{fig:supp_comp_web}), both WildDet3D and \model{} achieve tight metric 3D alignment while Gemini~4 Argon frequently drifts in depth, scale, or orientation; \model{} preserves this geometric accuracy across complex language instructions and self-estimated $\hat{K}$ on web images as well.
    \item \textbf{Dense Multi-Object Detection}: In crowded benchmark and multi-target web scenes (see \cref{fig:supp_comp_dense}), parallel set decoding allows \model{} to recover targets with coherent 3D scale and depth ordering—in contrast to Gemini~4 Argon's floating cuboids around people and misaligned boxes on cups and chairs—while matching or surpassing WildDet3D's recall.
\end{itemize}

\subsection{Failure Cases}
\label{sec:supp_failures}

\cref{fig:supp_failure_cases} illustrates failure patterns across web images:
\begin{itemize}
    \item \textbf{Distant / Thin Structures (Case~1)}: A distant pillar is localized at a plausible depth ($z = 42.3$\,m), but its targetness ($s = 0.31$) falls below the $0.35$ threshold.
    \item \textbf{Affordance Ambiguity (Case~2)}: Under an implicit functional query about shared seating, the model incorrectly identifies museum plinths rather than benches.
    \item \textbf{Anchor Leakage \& Symmetry (Cases~3--4)}: Relational queries can trigger a secondary box on the anchor itself (Case~3) or on the symmetric counterpart of the target, \eg, the left shelves in addition to the queried right-side shelves (Case~4).
    \item \textbf{Part-vs.-Whole Ambiguity (Case~5)}: For an articulated excavator, the model outputs boxes for both the full machine and its bucket.
    \item \textbf{Extreme Crowd Occlusion (Case~6)}: In a dense marathon crowd, heavy mutual occlusion leaves only 2 detections above the threshold.
\end{itemize}

\section{\engine{} \& Dataset Details}
\label{sec:supp_data_engine}

\begin{figure*}[t]
    \centering
    \includegraphics[width=1.0\textwidth]{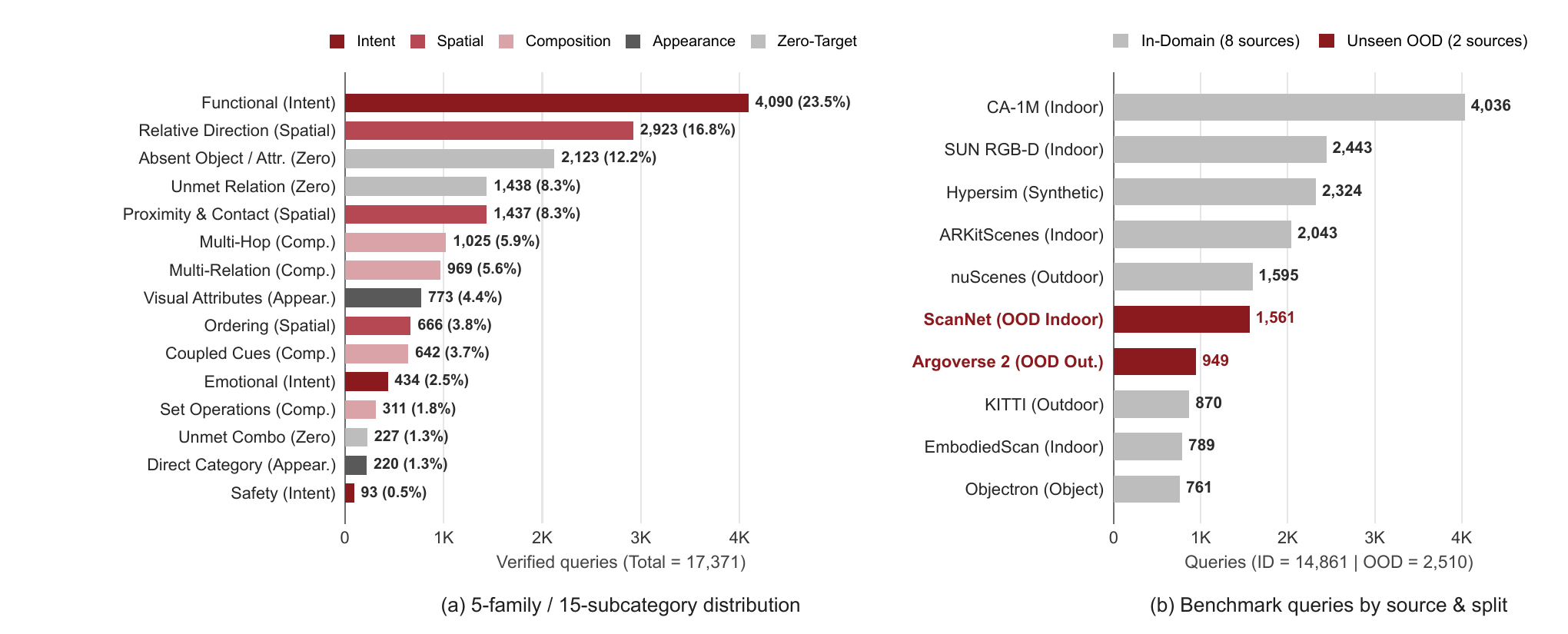}
    \vspace{-7mm}
    \caption{\textbf{Taxonomic and source distribution of \bench{}.}
    (a) Verified queries per subcategory, colored by family. (b) Queries per source, split into 8 in-domain and 2 unseen OOD sources.}
    \label{fig:supp_taxonomy_dist}
    \vspace{-1mm}
\end{figure*}

\subsection{Data Unification and Benchmark Composition}
\label{sec:supp_sources}

\noindent\textbf{Unified 3D Geometry Representation.}
Across all training sources and evaluation benchmarks (Omni3D~\cite{brazil2023omni3d}, WildDet3D-Bench~\cite{huang2026wilddet3d}, Argoverse~2~\cite{wilson2023argoverse}, ScanNet~\cite{dai2017scannet}, and \bench{}), we normalize each frame into a shared camera-space format:
\begin{itemize}
    \item \textbf{Camera Coordinate Frame}: OpenCV pinhole convention with $+X$ pointing right, $+Y$ pointing down, and $+Z$ pointing forward along the optical axis, in meters.
    \item \textbf{Cuboid Parameterization}: Each 3D bounding box is represented by its metric center $\mathbf{c} = [x, y, z]^\top \in \mathbb{R}^3$, local box extents $\mathbf{d} = [w, h, l]^\top \in \mathbb{R}_+^3$, camera-frame rotation matrix $\mathbf{R} \in \mathrm{SO}(3)$, and 8 metric corners $\mathbf{C} \in \mathbb{R}^{8\times 3}$, alongside its projected 2D bounding box in source-image pixels and the $3\times 3$ pinhole intrinsics matrix $K$.
    \item \textbf{Depth Supervision}: Sensor-native metric depth is preserved wherever available (\eg, RGB-D indoor scans and LiDAR-projected outdoor frames) and completed into dense metric depth maps via LDCM~\cite{yu2026large}, used only for training-time surface-point supervision.
\end{itemize}

\vspace{+1mm}
\noindent\textbf{Benchmark Composition.}
\cref{fig:supp_taxonomy_dist} details the 17,371 human-reviewed queries of \bench{}. Across the five families, \emph{Spatial} contains 5,026 queries, \emph{Intent} 4,617, \emph{Zero-Target} 3,788, \emph{Composition} 2,947, and \emph{Appearance} 993. By source, 14,861 queries come from 8 held-out in-domain sources and 2,510 from the two unseen OOD sources, ScanNet (1,561) and Argoverse~2 (949). Following recent grounding benchmarks that rely on human-in-the-loop filtering and multi-round quality checks~\cite{liu2026omnicompass}, every query has passed the multi-round human cross-checking described in \cref{sec:benchmark}.

\subsection{Query Generation and Verification Prompts}
\label{sec:supp_engine_prompts}
Like automatic data engines that synthesize instruction data for MLLMs at scale~\cite{zhang2025mavis}, \engine{} decouples query generation from target verification into two independent VLM stages powered by Gemini~3.8 Flash~\cite{google2026gemini38flash}. We detail the prompts separately for the \emph{positive} and \emph{zero-target} branches.

\begin{promptfloat}
\begin{promptbox}{Prompt 1: Positive Stage-1 Query Generation (Modular Template)}
\promptsec{Shared Generation Rules.}
Generate up to 3 distinct, concise English referring expressions from one scene image and available\_categories (category names and annotated bounding-box counts). Follow the supplied question-type and single/multiple rules for every query.
\begin{promptlist}
    \item Ground descriptions in visible evidence; do not invent properties or events. Bounding-box counts are annotation information, not answer counts.
    \item Each query must define a clear, complete answer set with the required cardinality. Skip ambiguous or unsupported queries; avoid duplicates and trivial paraphrases.
    \item The categories field must list all and only target categories, using exact names from available\_categories. Omit queries with targets outside these categories. Reference objects need not belong to available\_categories; include their categories only if they are also answer targets.
    \item Output queries and target categories only, without instance answers, IDs, coordinates, explanations, or annotation metadata in the query text.
\end{promptlist}
\promptsep
\promptsec{Query-Type Module (1 of 12 Selected per Request).}
\emph{Appearance (2 Types):}
\begin{promptlist}
    \item \textbf{Visual Attributes}: Describe the target using its category and clearly visible intrinsic visual attributes, such as color, material, texture, pattern, or shape. Do not rely on an active extrinsic spatial relation, functional scenario, or relation chain; generic scene setting or passive placement (\eg, ``in the room'', ``on the table'') may appear only as non-disambiguating context.
    \item \textbf{Direct Category}: Refer directly to the target by its category name (and optional count or scope such as ``all'' when multiple instances are requested), using at most generic scene context without fine-grained distinguishing attributes or active extrinsic spatial relations.
\end{promptlist}
\emph{Spatial (3 Types):}
\begin{promptlist}
    \item \textbf{Relative Direction}: Identify targets using one active projective or directional relation (\eg, ``to the left/right of'', ``in front of'', ``behind'', ``above/below'', or ``between'') relative to a clearly identifiable anchor. The directional condition must exclude other valid candidates and be necessary to determine the answer.
    \item \textbf{Proximity \& Contact}: Identify targets using one active peer-object proximity, physical support, contact, or partial-occlusion relation (\eg, ``next to'', ``near'', ``touching'', ``leaning against'', or ``partially behind'') relative to a clearly visible anchor. Ground contact, support, or occlusion in visible geometric cues rather than 2D image proximity alone.
    \item \textbf{Ordering}: Identify targets by spatial ordering or comparative ranking within a clearly defined group (\eg, ``closest to the camera'', ``farthest'', ``leftmost'', ``taller'', or ``first three cars''), supported by clear 3D scene geometry rather than image height or apparent size alone.
\end{promptlist}
\emph{Intent (3 Types):}
\begin{promptlist}
    \item \textbf{Functional}: Ask for targets based on their ordinary functional utility or everyday task affordance supported by visible objects. Do not name any target category or an obvious synonym in the query.
    \item \textbf{Emotional}: Frame the query around a hypothetical feeling, comfort, or aesthetic preference paired with a concrete activity, asking for targets whose visible properties or ordinary uses support that activity. Avoid purely subjective choices or assumptions about anyone's actual emotions, and do not name any target category directly.
    \item \textbf{Safety}: Describe a hypothetical safety, protection, or hazard-avoidance need and ask for targets with an appropriate use grounded in visible objects. Do not imply that a dangerous event is occurring or assume hidden hazards, object condition, protective ratings, or unsupported capabilities, and do not name any target category directly.
\end{promptlist}
\emph{Composition (4 Types):}
\begin{promptlist}
    \item \textbf{Multi-Hop}: Use a first relation or ranking to identify an unambiguous intermediate anchor relative to another visible object, then a second relation to locate the targets from that anchor. Both hops must be necessary; use a single coherent anchor chain rather than joining unrelated queries.
    \item \textbf{Multi-Relation}: Constrain the target set simultaneously with two or more independent active extrinsic spatial relations relative to clearly identifiable anchor(s), such that removing any single relation changes the answer set or introduces ambiguity.
    \item \textbf{Coupled Cues}: Identify targets by combining two or more distinct fine-grained intrinsic visual attributes with an active extrinsic directional, comparative, or peer-proximity spatial relation so that neither appearance nor spatial relation alone suffices.
    \item \textbf{Set Operations}: Define a visible base set together with either an explicit exclusion (set difference) or an explicit union of two independently described target subsets. Both subset definitions must be clear, and the final answer set must remain nonempty and match the exact set operation.
\end{promptlist}
\promptsep
\promptsec{Cardinality Module (1 of 2 Selected per Request).}
\begin{promptlist}
    \item \textbf{Single}: Generate a query whose full answer set contains \emph{exactly one} instance. Do not choose one arbitrary instance when other visible objects also match. Clearly supported distinguishing conditions may be used while preserving the requested question-type rules. Use singular wording appropriate to the single target.
    \item \textbf{Multiple}: Generate a query whose full answer set contains \emph{at least two} instances. Define a coherent shared condition and cover every matching instance, including cross-category matches when permitted. Do not omit matches, add non-matching instances, or combine unrelated questions. Use plural wording appropriate to the target set.
\end{promptlist}
\promptsep
\promptsec{Output Format.}
Return only a JSON array, or [] if no suitable queries exist. Each item has: query\_type (the supplied question type), answer\_cardinality (single or multiple), query (the English referring expression or question), and categories (a nonempty list of distinct target category names), followed by a format-only example matching the requested cardinality.
\end{promptbox}
\end{promptfloat}

\begin{promptfloat}
\begin{promptbox}{Prompt 2: Positive Stage-2 Category-Filtered 3D SoM Verification}
\promptsec{Role \& Inputs.}
Identify all objects that match the referring expression in the image. The image contains numbered bounding boxes, and the ID-to-category mapping lists all selectable objects marked in this image. Use the image and expression to determine the answer; category labels alone are not sufficient.
\promptsep
\promptsec{Answer Selection Rules.}
\begin{promptlist}
    \item Select all and only the objects that satisfy the expression.
    \item Evaluate the complete expression, including attributes, relations, functions, and exclusions when present.
    \item Reference objects may be unmarked; do not select them unless they are also answer targets.
    \item Do not infer the answer from box color, ID values, or numbering order.
    \item If any matching target has no selectable ID, return answerable=false.
    \item If the expression is ambiguous, no target matches, or the complete answer cannot be determined, return answerable=false.
    \item If a necessary box or ID cannot be clearly associated with an object, return answerable=false.
    \item Use only IDs present in both the image and the ID-to-category mapping.
\end{promptlist}
\promptsep
\promptsec{Dynamic Inputs \& Output Format.}
Appends the current referring expression and ID-to-category mapping (\{id: category, ...\}), followed by the single 3D SoM image. Return only one JSON object with two fields: answerable (true if a complete, unambiguous answer can be determined; otherwise false) and target\_ids (all matching integer IDs without duplicates; nonempty iff answerable=true, else []), illustrated by three format-only examples ([1], [1, 3], and answerable=false with []).
\end{promptbox}
\end{promptfloat}

\begin{promptfloat}
\begin{promptbox}{Prompt 3: Zero-Target Stage-1 Synthesis and Stage-2 Raw-RGB Re-Check}
\promptsec{Part A --- Stage-1 Zero-Target Synthesis (Raw RGB Only).}
Generate up to 3 distinct, concise English referring expressions (within 50 words) from one unmarked scene image that are contextually natural for the scene yet match \emph{zero} visible objects anywhere in the image. Follow the requested negative type:
\begin{promptlist}
    \item \textbf{Category} (\emph{not in the image}): Name an object category contextually fitting for this scene (\eg, an apple in a kitchen, a traffic cone on a street) that is completely absent from the image, including occluded and background regions.
    \item \textbf{Attribute} (\emph{attribute absent}): Refer to an object category visibly present in the image paired with a clearly incompatible intrinsic visual attribute (\eg, color, material, or shape) satisfied by none of the visible instances.
    \item \textbf{Relation} (\emph{relation unmet}): Combine a visible object category and a clearly visible anchor using an extrinsic spatial, support, or contact relation that holds for none of the visible instances.
    \item \textbf{Combination} (\emph{compositional; never jointly met}): Combine multiple visual attributes and/or spatial relations relative to visible anchors such that individual cues may appear separately in the scene, but no single visible object satisfies all conditions simultaneously.
    \item Keep wording natural and consistent with positive referring expressions; avoid absurd out-of-context items, trivial negations, or any mention of boxes, IDs, annotations, or the camera. Return only a JSON array of \{negative\_type, query\} objects, or [] if no clean negative exists.
\end{promptlist}
\promptsep
\promptsec{Part B --- Stage-2 Independent Raw-RGB Re-Check (No SoM).}
Given one unmarked raw RGB image and a single English referring expression, independently judge whether \emph{any} visible object anywhere in the image satisfies the complete expression (including partially visible or background objects):
\begin{promptlist}
    \item Verify every stated category, visual attribute, spatial relation, and joint combination strictly against visible RGB evidence, without assuming whether a match exists.
    \item Output verdict=``no\_match'' only when you are certain that no visible object satisfies the query; output verdict=``match'' if any visible object satisfies it, or verdict=``ambiguous'' whenever occlusion, low visibility, or phrasing leaves any doubt.
    \item Return only a JSON object \{verdict, reason\}, where verdict is one of ``no\_match'', ``match'', or ``ambiguous'', and reason briefly cites the visible evidence.
\end{promptlist}
\end{promptbox}
\end{promptfloat}

\vspace{+1mm}
\noindent\textbf{Positive Queries: Stage-1 Generation.}
The VLM generates the referring and reasoning expressions from the unmarked RGB image together with its annotated categories and instance counts. A scheduler assigns each frame one (query\_type, answer\_cardinality) pair out of $12 \times 2 = 24$ combinations, covering the 12 positive query types of the \emph{Appearance}, \emph{Spatial}, \emph{Intent}, and \emph{Composition} families with single or multiple targets. Composing requests from scheduled type and cardinality slots, rather than free-form sampling, keeps the type distribution controllable. Each request instantiates the modular template in \textbf{Prompt~1} by concatenating the shared generation rules, the selected query-type module, the selected cardinality module, the frame's available\_categories JSON, and the output format.

\noindent\textbf{Positive Queries: Stage-2 SoM Verification.}
For each format-valid expression, \engine{} retrieves all in-frame ground-truth instances of the Stage-1 target categories and projects their 3D cuboids onto the image with integer instance IDs to form a Set-of-Mark (SoM) image~\cite{yang2023set}. An independent VLM call then inspects the SoM image, the query, and the ID-to-category mapping to select the matching IDs (see \textbf{Prompt~2}). A query is retained only if Stage~2 returns answerable=true with valid, unique IDs whose count matches the Stage-1 cardinality (\ie, $|\hat{\mathcal{T}}|=1$ for single, $|\hat{\mathcal{T}}|\ge 2$ for multiple); each verified ID is then bound to its ground-truth 3D box.

\vspace{+1mm}
\noindent\textbf{Zero-Target Queries: Stage-1 Synthesis and Stage-2 Re-Check.}
Because unannotated objects may appear in a frame, synthesizing negative queries from category lists alone can introduce false negatives. \engine{} therefore runs a separate two-stage pipeline on the raw RGB image without SoM overlays (see \textbf{Prompt~3}). In Stage~1, given \emph{only} the raw image and a scheduled negative type, the VLM generates up to 3 scene-consistent descriptions that match no visible object, using one of four modes: \textbf{Category} (\emph{not in the image}), \textbf{Attribute} (\emph{attribute absent}), \textbf{Relation} (\emph{relation unmet}), and \textbf{Combination} (\emph{never jointly met}). In the benchmark taxonomy, Category and Attribute negatives form the \emph{Absent Object / Attr.} subcategory, while Relation and Combination negatives form \emph{Unmet Relation} and \emph{Unmet Combo}, respectively. In Stage~2, an independent VLM judge re-checks each query on the raw image and returns no\_match, match, or ambiguous; only no\_match queries are retained and paired with an empty target set ($\mathcal{T} = \emptyset$).

\section{Baseline Protocols}
\label{sec:supp_eval_protocols}

\subsection{VLM Direct 3D Box Prediction}
\label{sec:supp_gemini_protocol}

All proprietary and open-source VLM baselines in \cref{tab:main_results} directly predict metric 3D bounding boxes from the RGB image, the natural-language query, and the camera intrinsics $K$:
\begin{itemize}
    \item \textbf{Prompt Format}: Each request supplies the image dimensions $(W \times H)$, the $3\times 3$ pinhole intrinsics $K$ in source-image pixels (or asks the model to provide an estimated $\hat{K}$ from uncalibrated web images), the grounding query, and the metric 3D output format in OpenCV camera coordinates (see \textbf{Prompt~4}).
    \item \textbf{Decoding}: Queries are run with a temperature $0.5$ and an $8{,}192$-token output limit.
    \item \textbf{Parsing \& Scoring}: Predicted centers, extents, and rotation matrices are parsed into the unified cuboid representation $(\mathbf{c}, \mathbf{d}, \mathbf{R})$. Because VLMs do not output calibrated objectness scores, every syntactically valid box receives a uniform confidence $s_i = 1.0$ in output order.
\end{itemize}

\begin{promptfloat}
\begin{promptbox}{Prompt 4: Direct 3D Grounding Prompt (VLM Baselines)}
\promptsec{Task.} Perform monocular 3D object grounding. Source image dimensions: \promptvar{<W> x <H>} pixels. Known camera intrinsics $K$: \promptvar{[[fx, 0, cx], [0, fy, cy], [0, 0, 1]]}. Locate every instance of: \promptvar{<query>}.
\promptsep
\promptsec{Output Format \& Constraints.}
\begin{promptlist}
    \item Return structured JSON only, listing $K$ and each detected object's label, metric 3D center $[x, y, z]$ (m), positive local extents $[dx, dy, dz]$ (m), and $3\times 3$ right-handed camera-frame rotation matrix.
    \item Use OpenCV camera coordinates ($+X$ right, $+Y$ down, $+Z$ forward, in meters); estimate metric depth and size from RGB perspective and never output pixel or normalized 2D coordinates for 3D values.
    \item Use the supplied $K$ verbatim when provided; return up to $100$ individually localized objects without boxing an entire group as one object.
    \item If no matching target is visible, return an empty object list; never invent hidden targets.
\end{promptlist}
\end{promptbox}
\end{promptfloat}

\subsection{WildDet3D Direct Prediction}
\label{sec:supp_wilddet_protocol}

To evaluate the promptable 3D detector WildDet3D~\cite{huang2026wilddet3d} directly on free-form language queries:
\begin{itemize}
    \item \textbf{Inputs \& Preprocessing}: The official multi-prompt WildDet3D model receives the RGB image resized to its native $1008\times 1008$ canvas, the complete natural-language query as its text prompt, and the ground-truth camera intrinsics $K$ (with no depth input).
    \item \textbf{Inference \& Post-Processing}: Inference runs in full precision with canonical rotation alignment, no score pre-filtering, and native 3D NMS at $\text{IoU}=0.6$, keeping up to $100$ predictions per query ranked by the combined 2D/3D confidence score.
\end{itemize}

\subsection{WildDet3D-Agent Cascaded Protocol}
\label{sec:supp_agent_protocol}

The cascaded baseline WildDet3D-Agent~\cite{huang2026wilddet3d} decouples language reasoning from 3D lifting via a 2D grounding VLM followed by box-prompted 3D detection, an instance of the broader agentic paradigm in which a multimodal model reasons over visual evidence and delegates sub-tasks to external tools~\cite{xu2026viewcraft}:
\begin{itemize}
    \item \textbf{Stage 1 (2D Grounding via Tool Calling)}: Qwen3-VL-8B-Instruct~\cite{bai2025qwen3} is queried with only the RGB image and the original text prompt (temperature $0.7$, top-$p$ $0.8$, top-$k$ $20$, $8{,}192$-token limit) and uses its structured 2D box-grounding tool interface to propose up to $8$ 2D bounding boxes with short object labels.
    \item \textbf{Stage 2 (Box-Prompted 3D Lifting)}: Each predicted 2D box is paired with its generated label and passed as a box prompt to WildDet3D together with the ground-truth intrinsics $K$. The resulting 3D cuboids are merged in prompt order per query.
    \item \textbf{Empty-Output Handling}: Queries for which Stage~1 emits no tool call or an invalid one yield an empty prediction set and remain in the evaluation denominator.
\end{itemize}

\section{Implementation Details}
\label{sec:supp_model_exp}

\subsection{Implementation Details}
\label{sec:supp_impl_details}

\noindent\textbf{Training Recipe.}
\cref{tab:supp_recipe,tab:supp_recipe_sources} summarize the two-stage schedule. Stage-1 runs one epoch over a budgeted multi-source mixture in which each source and task is repeated a fixed number of times, from 0.25 epoch for large-scale sources up to 36 epochs for small benchmarks such as KITTI and nuScenes; all referring data are seen twice. This coarse-to-fine split pairs broad multi-source learning with a short rebalanced refinement. We use only supervised set-prediction losses; reinforcement-learning post-training such as DPO~\cite{rafailov2023direct} or GRPO~\cite{shao2024deepseekmath}, which has proven effective for VLM-based detection~\cite{jiang2026detect}, is complementary and left for future work.

\begin{wraptable}{r}{0.52\linewidth}
\vspace{-0.5\baselineskip}
\centering
\captionsetup{font={footnotesize,color=vclabinksoft},skip=4pt}
\caption{\textbf{Two-stage training recipe of \mbox{\model{}}.} Training samples are counted after source- and task-specific repeat sampling within one recipe epoch, not as unique images or object prompts. Per-source shares and epochs are listed in \cref{tab:supp_recipe_sources}.}
\label{tab:supp_recipe}
\scriptsize
\setlength{\tabcolsep}{4pt}
\renewcommand{\arraystretch}{1.04}
\begin{tabularx}{\linewidth}{lYY}
\toprule
 & \textbf{Stage-1} & \textbf{Stage-2} \\
\midrule
\rowcolor{groupbg} \multicolumn{3}{l}{\emph{\textbf{Optimization}}} \\
Initialization & Qwen3.5-2B + LoRA & Stage-1 final ckpt. \\
Recipe epochs & 1 & 1 \\
Training steps & 44,208 & 2,000 \\
Global batch size & 1,024 & 256 \\
Base learning rate & $2\times10^{-4}$ & $2\times10^{-6}$ \\
Warm-up steps & 500 & 100 \\
\midrule
\rowcolor{groupbg} \multicolumn{3}{l}{\emph{\textbf{Data Volume}}} \\
Training samples & 45M & 0.5M \\
\bottomrule
\end{tabularx}
\vspace{-0.6\baselineskip}
\end{wraptable}

\noindent\textbf{Backbone and Multi-Layer Feature Fusion.}
\model{} builds upon Qwen3.5-2B~\cite{qwen3.5} (\cref{fig:method}) with all-linear LoRA~\cite{hu2022lora} adaptation ($r=16$, $\alpha=64$, dropout $0.05$) applied to both the vision and language linear layers, while keeping the pretrained base weights frozen. LoRA has been found to preserve pretrained VLM representations better than full fine-tuning when transferring VLMs to embodied action learning~\cite{lin2026rethinking}. Input RGB images are mapped onto a fixed $1024\times 1024$ square canvas (aligned to Qwen3.5's factor-32 patch-merge grid) via aspect-ratio-preserving scaling---with uniform random scale jitter in $[0.75, 1.25]$ during training and unit scale at inference---followed by center cropping (when scaled beyond $1024\,\text{px}$) and symmetric center padding. Camera intrinsics $K$, 2D bounding boxes, and visual prompt coordinates undergo the same transformation. The multi-layer fusion module concatenates hidden states from 5 uniformly spaced Qwen3.5 layers, projects them via a linear layer and RMSNorm~\cite{zhang2019root} to $D=1024$ channels, and feeds the memory $\mathbf{M}$ into a 6-layer, 16-head DETR-style~\cite{carion2020end} 3D set decoder (FFN width $4096$).

\begin{table*}[t]
\centering
\caption{\textbf{Per-source data mixture and epochs.} Share is the percentage of all training samples in each stage. Epochs are given per task (Category / Visual prompt / Referring \& reasoning) as the number of training samples divided by the size of that subset; category samples include synthesized zero-target negatives. Stage-2 resamples the Stage-1 subsets (half replayed Stage-1 samples, half focused category and visual-prompt pairs), so its epochs are measured in the same units and can be fractional. ``--'' denotes a task not used for that source.}
\label{tab:supp_recipe_sources}
\vspace{-0.5mm}
\footnotesize
\setlength{\tabcolsep}{5.0pt}
\renewcommand{\arraystretch}{0.95}
\begin{tabularx}{\textwidth}{l*{8}{Y}}
\toprule
& \multicolumn{4}{c}{\textbf{Stage-1} (44,208 steps)} & \multicolumn{4}{c}{\textbf{Stage-2} (2,000 steps)} \\
\cmidrule(lr){2-5}\cmidrule(lr){6-9}
Source & Share (\%) & Cat. & Visual & Ref. & Share (\%) & Cat. & Visual & Ref. \\
\midrule
Hypersim~\cite{roberts2021hypersim} & 24.0 & 24 & 24 & 2 & 33.8 & 0.24 & 1.22 & 0.02 \\
ARKitScenes~\cite{baruch2021arkitscenes} & 14.3 & 24 & 24 & 2 & 15.4 & 0.20 & 0.68 & 0.02 \\
FoundationPose (synthetic)~\cite{wen2024foundationpose} & 10.3 & 1 & 1 & 2 & 1.2 & $<$0.01 & $<$0.01 & 0.01 \\
nuScenes~\cite{caesar2020nuscenes} & 9.0 & 36 & 36 & 2 & 14.4 & 0.44 & 1.30 & 0.02 \\
Objects365~\cite{shao2019objects365} & 6.5 & 0.25 & -- & -- & -- & -- & -- & -- \\
EmbodiedScan-ARKitScenes~\cite{wang2024embodiedscan,baruch2021arkitscenes} & 6.3 & 1 & 2 & 2 & 1.3 & $<$0.01 & $<$0.01 & 0.02 \\
WildDet3D~\cite{huang2026wilddet3d} & 5.0 & 3 & 3 & -- & 2.4 & 0.01 & 0.04 & -- \\
Objectron~\cite{ahmadyan2021objectron} & 4.4 & 24 & 24 & 2 & 15.1 & 0.98 & 0.99 & 0.02 \\
EmbodiedScan-3RScan~\cite{wang2024embodiedscan,wald2019rio} & 4.2 & 1 & 2 & 2 & 1.4 & $<$0.01 & $<$0.01 & 0.02 \\
CODa~\cite{zhang2024toward} & 3.8 & 6 & 6 & 2 & 0.9 & 0.01 & 0.01 & 0.02 \\
OpenImages V6~\cite{kuznetsova2020open} & 2.7 & 0.25 & -- & -- & -- & -- & -- & -- \\
CA-1M~\cite{lazarow2025cubify} & 2.6 & -- & 2 & 2 & 0.9 & -- & $<$0.01 & 0.02 \\
EmbodiedScan-Matterport3D~\cite{wang2024embodiedscan,chang2017matterport3d} & 2.0 & 1 & 2 & 2 & 0.7 & $<$0.01 & $<$0.01 & 0.02 \\
SUN RGB-D~\cite{song2015sun} & 1.7 & 24 & 24 & 2 & 8.1 & 1.06 & 3.17 & 0.02 \\
Waymo~\cite{sun2020scalability} & 1.5 & 6 & 6 & 2 & 0.3 & 0.01 & 0.01 & 0.02 \\
KITTI~\cite{geiger2013vision} & 1.3 & 36 & 36 & 2 & 3.7 & 0.99 & 2.37 & 0.02 \\
3EED~\cite{li20253eed} & 0.5 & 6 & 6 & 2 & 0.2 & 0.01 & 0.01 & 0.02 \\
\bottomrule
\end{tabularx}
\vspace{-1mm}
\end{table*}

\vspace{+1mm}
\noindent\textbf{Camera Head.}
A lightweight auxiliary camera head regresses log-space focal lengths $(\log \hat{f}_x, \log \hat{f}_y)$ and principal-point offsets $(\hat{c}_x, \hat{c}_y)$ under a Smooth-$L_1$ loss $\mathcal{L}_{\mathrm{cam}}$ ($\lambda_{\mathrm{cam}} = 1.0$), supervised with the ground-truth $K$ of every training image. As described in \cref{sec:method_decoding}, ground-truth $K$ is always used in the virtual-depth coder and the Hungarian matcher during training; at inference, the given $K$ is used when available and the predicted $\hat K$ otherwise.

\vspace{+1mm}
\noindent\textbf{Hungarian Matching and Detection Loss ($\mathcal{L}_{\mathrm{det}}$).}
For language and category prompts ($N=600$ learned queries), bipartite Hungarian matching~\cite{kuhn1955hungarian,carion2020end} between the predicted set $\hat{\mathcal{Y}} = \{(\hat{s}_i, \hat{b}_i^{2D}, \hat{B}_i^{3D})\}_{i=1}^{N}$ and ground-truth targets $\mathcal{Y}^* = \{(b_j^{2D*}, B_j^{3D*})\}_{j=1}^{M}$ minimizes the assignment cost:
\begin{equation}
\begin{aligned}
    \mathcal{C}_{\text{match}}(i, j) &= \lambda_{\text{cls}}\,\mathcal{C}_{\text{focal}}(\hat{s}_i, 1) + \lambda_{L_1}\,\|\hat{b}_i^{2D} - b_j^{2D*}\|_1 \\
    &\quad + \lambda_{\text{giou}}\big(1 - \mathrm{GIoU}(\hat{b}_i^{2D}, b_j^{2D*})\big) \\
    &\quad + \lambda_{\text{proj}}\,\|\hat{\mathbf{u}}^{\text{proj}}_i - \mathbf{u}^{\text{proj}*}_j\|_1,
\end{aligned}
    \label{eq:supp_matcher}
\end{equation}
where $\hat{\mathbf{u}}^{\text{proj}}_i$ and $\mathbf{u}^{\text{proj}*}_j$ denote normalized projected 3D box centers on the image plane. For point and 2D-box prompts, queries are matched one-to-one by prompt order without Hungarian search. Given matched pairs $\mathcal{I}_{+}$, $\mathcal{L}_{\mathrm{det}}$ combines a sigmoid focal loss~\cite{lin2017focal} on targetness $s_i$, 2D box $L_1$ and GIoU~\cite{rezatofighi2019generalized} losses, a projected-center offset $L_1$ loss, a virtual-depth Smooth-$L_1$ loss (canonical focal length $f_{\mathrm{ref}}=900$), a log-dimension $L_1$ loss on $\mathbf{d}_i$, and a 6D rotation~\cite{zhou2019continuity} / corner alignment loss on $\mathbf{R}_i$. Contrastive denoising queries~\cite{li2022dn,zhang2022dino} ($\mathcal{L}_{\mathrm{aux+dn}}$) inject positive and negative 2D anchor perturbations at every decoder layer. Together with the training-only $4\times 4$ grid surface-lifting loss $\mathcal{L}_{\mathrm{lift}}$ ($\lambda_{\mathrm{lift}} = 0.2$), a single model checkpoint is evaluated across all benchmarks and prompt types.

\subsection{Zero-Target Rejection Analysis}
\label{sec:supp_zt_analysis}

\begin{figure}[!htb]
\centering
\captionsetup{font={footnotesize,color=vclabinksoft},skip=4pt}
\begin{minipage}[t]{0.50\textwidth}
\vspace{0pt}
\centering
\includegraphics[width=\linewidth]{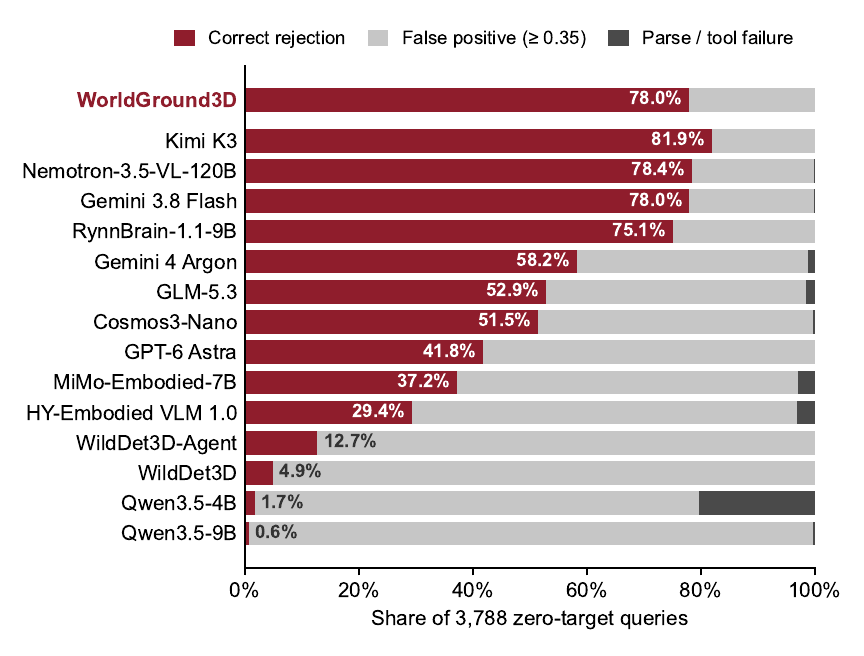}
\caption{\textbf{Zero-target hallucination analysis on \bench{}.}
Decomposition of all 3,788 zero-target queries into correct rejections ($\max_i s_i < 0.35$ or empty output), false positives ($\max_i s_i \ge 0.35$), and parsing/tool-call failures (scored as incorrect).}
\label{fig:supp_zt_analysis}
\end{minipage}\hfill
\begin{minipage}[t]{0.47\textwidth}
\vspace{0pt}
\centering
\captionof{table}{\textbf{Zero-target rejection accounting on \bench{} ($|\mathcal{Q}_{\text{neg}}| = 3{,}788$).}
For each model, Correct $+$ Valid FP ($\max_i s_i \ge 0.35$) $+$ Failed $= 3{,}788$. Best and second-best ZT are in \textbf{bold} and \underline{underlined}.}
\label{tab:supp_zt_breakdown}
\scriptsize
\setlength{\tabcolsep}{3.5pt}
\renewcommand{\arraystretch}{0.96}
\resizebox{\linewidth}{!}{%
\begin{tabular}{l rrrr}
\toprule
Model & Correct$\uparrow$ & Valid FP$\downarrow$ & Failed$\downarrow$ & \textbf{ZT} (\%)$\uparrow$ \\
\midrule
Kimi K3~\cite{team2026kimi} & 3,102 & 686 & 0 & \textbf{81.89} \\
Nemotron-3.5-VL-120B~\cite{jhunjhunwala2026nemotron} & 2,970 & 816 & 2 & \underline{78.41} \\
Gemini 3.8 Flash~\cite{google2026gemini38flash} & 2,955 & 830 & 3 & 78.01 \\
RynnBrain-1.1-9B~\cite{li2026rynnbrain} & 2,843 & 945 & 0 & 75.05 \\
Gemini 4 Argon~\cite{google2026gemini4argon} & 2,204 & 1,539 & 45 & 58.18 \\
GLM-5.3~\cite{zeng2026glm} & 2,003 & 1,725 & 60 & 52.88 \\
Cosmos3-Nano~\cite{nvidia2026cosmos3} & 1,950 & 1,828 & 10 & 51.48 \\
GPT-6 Astra~\cite{openai2026gpt6astra} & 1,583 & 2,205 & 0 & 41.79 \\
MiMo-Embodied-7B~\cite{hao2025mimo} & 1,411 & 2,266 & 111 & 37.25 \\
HY-Embodied VLM 1.0~\cite{wang2026hy} & 1,113 & 2,555 & 120 & 29.38 \\
WildDet3D-Agent~\cite{huang2026wilddet3d} & 480 & 3,308 & 0 & 12.67 \\
WildDet3D~\cite{huang2026wilddet3d} & 186 & 3,602 & 0 & 4.91 \\
Qwen3.5-4B~\cite{qwen3.5} & 63 & 2,955 & 770 & 1.66 \\
Qwen3.5-9B~\cite{qwen3.5} & 23 & 3,753 & 12 & 0.61 \\
\midrule
\rowcolor{oursred} \textbf{\model{}} & 2,954 & 834 & 0 & 77.98 \\
\bottomrule
\end{tabular}}
\end{minipage}
\end{figure}

Complementing \cref{tab:main_results}, \cref{fig:supp_zt_analysis} and \cref{tab:supp_zt_breakdown} break down zero-target rejection over all $3{,}788$ zero-target queries of \bench{}. Standalone WildDet3D and WildDet3D-Agent hallucinate 3D boxes on $95.1\%$ and $87.3\%$ of these queries, respectively, whereas \model{} correctly rejects $77.98\%$ without any parsing failures. Kimi K3 and Nemotron-3.5-VL-120B reject slightly more often, but their overall ODS is far lower (14.60 and 6.53 \vs 56.31; \cref{tab:main_results}).

\end{document}